\documentclass{article}
\PassOptionsToPackage{numbers,sort&compress}{natbib}
\usepackage[preprint]{icwm}
\usepackage[utf8]{inputenc}
\usepackage[T1]{fontenc}
\usepackage{amsmath,amsfonts,booktabs,graphicx,microtype,xcolor,pifont,enumitem}
\usepackage[hidelinks]{hyperref}
\usepackage{url}
\newcommand{\jle}{\textsc{JLE}}
\newcommand{\up}{\ensuremath{\uparrow}}

\newcommand{\na}{\textcolor{black!45}{--}}
\newcommand{\cmark}{\textcolor{green!45!black}{\ding{51}}}
\newcommand{\xmark}{\textcolor{black!45}{\ding{55}}}
\newcommand{\dir}[1]{#1\,\raisebox{0.15ex}{\scriptsize$\bullet$}}
\newcommand{\prox}[1]{#1\,\raisebox{0.15ex}{\scriptsize$\circ$}}
\newcommand{\tabstyle}{\centering\setlength{\tabcolsep}{4pt}\renewcommand{\arraystretch}{1.07}}
\title{JEPA's Last Exam: Benchmarking\\Decision-Relevant Distinctions in World Models}
\author{Zhewen He\quad Junyi Hu\quad Jiazhao Liang\quad Haomian Huang\quad Yi Fang\\New York University Abu Dhabi}
\begin{document}
\maketitle
\begin{abstract}
A world model that predicts in representation space is free to discard detail, but a decision fails when the discarded detail is what separates two outcomes. We introduce JEPA's Last Exam (\jle), a benchmark of which distinctions survive prediction and which of them a decision can use. It poses six questions about state, history, action, reuse, goals and risk in six domains, over 1,300 temporal records and controlled simulator branches, and evaluates 36 checkpoints. Questions come in pairs that share their candidates and require opposite answers, so a fixed preference cannot pass for understanding. Three findings emerge. First, model rankings depend on the question: with native scores, V-JEPA 2.1 g trails V-JEPA 2 g at matching temporal cadence and leads it by 48.7 points at locating change, in every domain, and action models swap order between object and pusher goals. Second, most predictors respond to the evidence in the right direction far more often than they make both correct choices, on cadence and on simulated object outcomes. Most failures repeat a single choice. Third, subtracting a history-free reference score repairs part of this gap without touching the forecast. It helps five of ten predictors on held-out records, harms two, and narrows the cadence gap between the two V-JEPA models, partly by lowering the stronger one. Simple image-change controls beat every predictor on average cadence, yet nine of ten predictors carry evidence on pairs that these controls miss. \jle{} turns a single accuracy into a diagnosis of whether the evidence is missing, unused or miscalibrated.

\medskip
{\centering\footnotesize\textbf{Project page:} \href{https://openhe-hub.github.io/jepa-le/}{\texttt{openhe-hub.github.io/jepa-le}}\\
\textbf{Code:} \href{https://github.com/openhe-hub/jepa-le}{\texttt{github.com/openhe-hub/jepa-le}}\\
\textbf{Data:} \href{https://huggingface.co/datasets/openhe/jepa-le}{\texttt{huggingface.co/datasets/openhe/jepa-le}}\par}
\end{abstract}
\section{Introduction}
\label{sec:intro}

\begin{figure}[t]
\centering
\includegraphics[width=\linewidth]{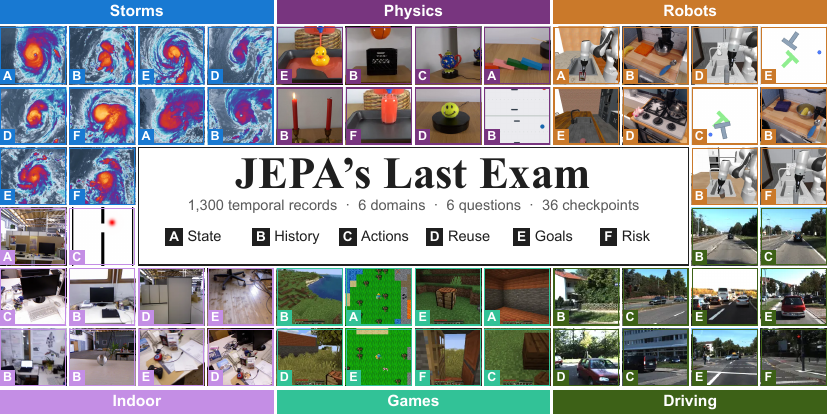}
\caption{\textbf{JEPA's Last Exam} poses six questions in six domains. Tiles show observations from the benchmark sources, and letters mark the question each tile illustrates. Image sources and licenses are listed in Appendix~\ref{app:data}.}
\label{fig:teaser}
\end{figure}

A robot pushes a T-shaped block and then parks its arm. A model that forecasts the arm perfectly and the block poorly will look accurate, because the two usually move together. The difference appears only when two plans park the arm in the same place and leave the block in different places. Choosing between those plans requires a distinction that an average prediction error never tests.

This situation is typical for joint-embedding predictive architectures (JEPAs), which forecast a representation of the future and not its pixels \citep{assran2023ijepa,vj,vj2}. Discarding unpredictable detail is their central advantage. It also raises a question that their training loss cannot answer: \emph{which distinctions between possible outcomes survive prediction, and which of them can a decision actually use?} The question reaches well beyond robotics. Two storms can look alike and differ in wind speed, a camera can move while the room stays fixed, and a player can walk past a tree or harvest it.

Current evaluations answer parts of this question. Some measure prediction against persistence \citep{persistence}, some intervene on actions in a simulator \citep{counter,fork}, and some trace a planning failure to one component \citep{diagnosis}. Each typically studies one question in one kind of environment and reports an accuracy or a rank correlation. Two gaps remain. A single accuracy does not say whether a model ignored the evidence or saw it and still preferred the same option. And a conclusion drawn from one question offers no guidance on whether it holds for the next one.

We introduce \emph{JEPA's Last Exam} (\jle), a diagnostic benchmark organized by six questions and six domains (Figure~\ref{fig:teaser}). Its unit is a pair of decisions with the same two candidates and opposite correct answers. The pair separates the \emph{response} of a score to the evidence from the \emph{decision} that the score produces. We then replace one component at a time, such as the forecast, the observed history or the scoring reference, to locate where a distinction is lost. The analysis follows three steps: what a representation \textbf{retains}, what a decision can \textbf{use}, and what a change of score can \textbf{repair}.

Evaluating 36 checkpoints from 19 method groups gives three main findings.
\begin{itemize}[leftmargin=1.2em,itemsep=1.5pt,topsep=2pt]
\item \textbf{Rankings depend on the question.} With native scores on the same recordings, V-JEPA 2.1 g trails V-JEPA 2 g by 19.1 points on cadence and leads by 48.7 points on location. The order flips in all six domains and again on 760 new records. Across ten predictors, 16 of 45 pairs swap on both sets, all involving an older V-JEPA model. Action models swap between object and pusher goals. The location advantage remains at equal input size and when the predictor sees only the last frame, so it comes from the representation and its readout, not the forecast.
\item \textbf{Response exceeds correct decisions.} On cadence, eight of ten predictors move their score in the right direction on 79.7--92.4\% of pairs but answer both questions correctly on only 5.0--27.7\%. The gap remains when small shifts are excluded. Most failures repeat one choice, which persistence explains in part. Eight of ten action models show this gap on PushT objects, while TwoRoom forecasts miss the evidence.
\item \textbf{Some failures can be repaired in the score.} We derive when one offset can fix both decisions and test a history-free correction selected on separate data. It raises DINO-Foresight by \ensuremath{+20.6} points on 1,063 later records but changes V-JEPA 2 g by \ensuremath{-5.1}. The cadence lead of V-JEPA 2 g over 2.1 g shrinks from 19.9 to 5.9 points, partly through this loss.
\end{itemize}
The scoring code, the index of all records, the cadence scores of every window and all inputs whose licenses permit redistribution are public through the project page.
\section{Related Work}
\label{sec:prior}

\paragraph{Predictive Representations and World Models.}
JEPAs predict hidden image or video regions in a learned space \citep{assran2023ijepa,vj}. V-JEPA 2 adds action-conditioned planning and V-JEPA 2.1 dense features \citep{vj2,vj21}. DINO-WM and JEPA-WMs plan with predicted visual features \citep{dinowm,jwm}, and LeWorldModel trains encoder and predictor jointly \citep{lewm}. In all of them, a feature distance also ranks outcomes. We test that second role.

\paragraph{World-Model Evaluation.}
Existing benchmarks score generated video by physical measurement, reactivity, human preference or agreement with real recordings \citep{piq,wmle,worldexam,wmbench,oracle}. Our name follows Humanity's Last Exam \citep{hle}. Diagnostic studies separate prediction from persistence \citep{persistence}, compare encoded with predicted outcomes \citep{misleads,diagnosis,onestep}, compare forward with reversed video \citep{tra}, trace visual changes through planning \citep{acpc,stage,actionground}, isolate the planner \citep{planner,searchscore}, show that latent distance favors the robot over the object \citep{graphanchors}, or replay alternative futures from one saved state \citep{counter,fork,touch}. Alrasheed et al.\ compare V-JEPA 2 and 2.1 on five robustness axes \citep{latentvideo}. Appearance also confounds prediction error \citep{surprise,localvoe}. Closest to us, Min et al.\ \citep{misleads} also score realized endpoints and split prediction error into a shared and an action-relative part, using oracle repairs. We keep the forecast fixed and ask for opposite decisions on shared candidates, also in recorded video (Table~\ref{tab:related}).

\begin{table}[t]
\tabstyle
\footnotesize
\setlength{\tabcolsep}{3.5pt}
\caption{\textbf{Benchmarks and diagnostic studies closest to \jle.} A check means that at least one test has the property. \emph{Domains}: three or more application domains. \emph{Recorded}: outcomes come from real recordings. \emph{Measured}: a physical quantity decides correctness. \emph{Branches}: alternative actions are executed from one state. \emph{Pairs}: one changed condition changes the correct outcome. \emph{Swap}: the encoded real endpoint replaces the predicted one in the same decision.}
\label{tab:related}
\begin{tabular}{@{}lcccccc@{}}
\toprule
Study & Domains & Recorded & Measured & Branches & Pairs & Swap \\
\midrule
Physics-IQ \citep{piq} & \xmark & \cmark & \xmark & \xmark & \xmark & \xmark \\
IntPhys 2 \citep{intphys2} & \xmark & \xmark & \xmark & \xmark & \cmark & \xmark \\
WorldModelBench \citep{wmbench} & \cmark & \xmark & \xmark & \xmark & \xmark & \xmark \\
World Models' Last Exam in Physics \citep{wmle} & \xmark & \xmark & \cmark & \xmark & \xmark & \xmark \\
What-If World \citep{whatif} & \xmark & \xmark & \xmark & \xmark & \cmark & \xmark \\
ContextWorld \citep{context} & \xmark & \xmark & \xmark & \xmark & \cmark & \xmark \\
Prediction or Persistence \citep{persistence} & \xmark & \cmark & \xmark & \xmark & \xmark & \xmark \\
Min et al. \citep{misleads} & \xmark & \xmark & \cmark & \cmark & \xmark & \cmark \\
\midrule
\jle{} (Ours) & \cmark & \cmark & \cmark & \cmark & \cmark & \cmark \\
\bottomrule
\end{tabular}
\end{table}

\paragraph{Paired Evaluation and Score Calibration.}
Both ingredients of our analysis are borrowed. Winoground's text score requires both choices in a pair to be correct, and its group score adds the reverse choices \citep{winoground}. Minimal Video Pairs applies the same rule to video questions \citep{mvp}. GroupMatch asks only whether the correct assignment has the higher total \citep{ttm}. Up to a tolerance, our $U$ is the text score and our $R$ is GroupMatch (Eq.~\ref{eq:pair}). IntPhys 2, What-If World and ContextWorld pair physical conditions \citep{intphys2,whatif,context}. ContextWorld, like our history test, fixes the current frame and changes the past. SpeedNet classifies playback speed \citep{speednet}, while cadence asks whether a forecast keeps it. Subtracting a reference score follows calibration with content-free inputs \citep{calibrate}, domain-conditional pointwise mutual information \citep{surfaceform} and debiasing with noise images, whose benefit varies across benchmarks \citep{priors}. We apply these tools to shared evidence across questions, domains and held-out sources, substitute one component at a time, and test when correction helps or hurts.
\section{The JLE Benchmark}
\label{sec:method}\label{sec:design}

\subsection{Six Questions in Six Domains}
\label{sec:questions}

Let $E$ encode an observation, let $P$ forecast from a history $h$ and optional actions $a$, and let $s$ score the forecast against a candidate observation $c$. A typical JEPA comparison is
\begin{equation}
S(h,a,c)=s\bigl(P(E(h),a),E_{\mathrm{target}}(c)\bigr).\label{eq:score}
\end{equation}
A low score has several possible causes. The target encoder may merge two outcomes that need different decisions, the predictor may miss the relevant change, or the score may favor one candidate whatever the evidence. \jle{} uses six questions to tell these causes apart.

\textbf{Representation.} \emph{A.~State}: does a distance match the same state across camera views or competing physical quantities? \emph{B.~History}: do two histories that end in the same image lead to different choices of future, and does a history indicate where the scene will change?
\textbf{Prediction.} \emph{C.~Actions}: does a different control change the predicted outcome of the manipulated object? \emph{D.~Reuse}: does a predicted intermediate state help predict a later one?
\textbf{Decision.} \emph{E.~Goals}: when the goal changes, does the preferred plan or view change with it? \emph{F.~Risk}: when some controls are hidden, what does the forecast say about the probability of an event?

\begin{table}[t]
\tabstyle\small
\caption{\textbf{Composition of \jle.} Cells count independent source groups per question and domain. Filled dots mark direct tests with replayed or independently measured outcomes, open dots mark observational proxies, and a dash marks a test without a defensible intervention. Questions reuse the same sources, so rows must not be added.}
\label{tab:coverage}
\begin{tabular*}{\linewidth}{@{\extracolsep{\fill}}lcccccc@{}}
\toprule
& Storms & Physics & Robots & Indoor & Games & Driving\\
\midrule
A.~State & \prox{163} & \prox{106} & \dir{5} & \prox{185} & \dir{192} & \dir{29}\\
B.~History & \prox{174} & \dir{108} & \dir{339} & \dir{204} & \dir{19} & \dir{229}\\
C.~Actions & \na & \prox{97} & \dir{320} & \dir{256} & \prox{8} & \prox{160}\\
D.~Reuse & \dir{174} & \dir{108} & \dir{339} & \dir{204} & \dir{19} & \dir{229}\\
E.~Goals & \dir{169} & \dir{128} & \dir{320} & \dir{204} & \dir{192} & \dir{206}\\
F.~Risk & \prox{174} & \prox{108} & \dir{132} & \prox{204} & \prox{192} & \prox{229}\\
\midrule
Temporal records & 174 & 108 & 355 & 226 & 208 & 229\\
\bottomrule
\end{tabular*}
\end{table}

Table~\ref{tab:coverage} lists the evidence behind each cell. Where outcomes can be replayed or measured independently, the cell is a direct test. Where only a log exists, it is a proxy and we do not read it causally. Storms admit no action intervention, so that cell stays empty.

\subsection{Paired Decisions}
\label{sec:paired}\label{sec:pairs}

\begin{figure}[t]
\centering
\includegraphics[width=\linewidth]{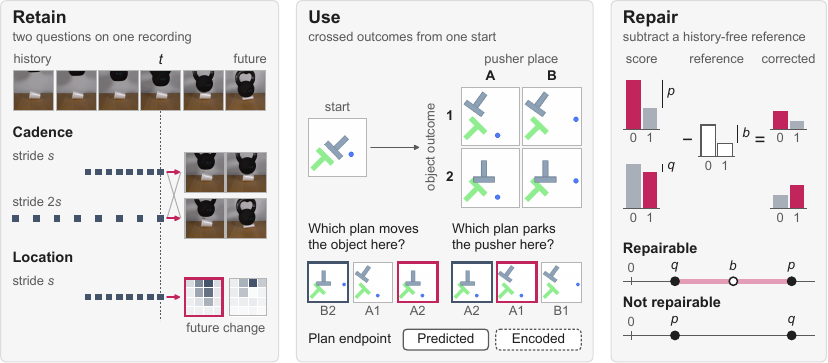}
\caption{\textbf{Retain, use, repair.} Red marks the correct answer. \emph{Retain}: histories (squares, one per observation) end at the same frame $t$. Cadence asks which continuation has the same stride, and location which change map belongs to its future. \emph{Use}: four executed plans cross two object outcomes with two pusher places. Each query shows a goal (blue outline) and two plans that differ only in the queried factor. \emph{Repair}: subtracting a history-free reference shifts both margins by $b$. Both choices become correct when $q<b<p$. Scores are schematic. Frames are from Physics-IQ \citep{piq}.}
\label{fig:design}
\end{figure}

For questions A, B, C and E we fix two candidates and vary the condition so that each candidate is correct once (Figure~\ref{fig:design}). Let $i$ index the condition and $j$ the candidate, ordered so that candidate $i$ is correct under condition $i$. Each condition is scored on its own, and we never require the model to use each candidate once. With margins $p$ and $q$ for candidate 0, define
\begin{equation}
p=S_{00}-S_{01},\qquad q=S_{10}-S_{11},\qquad
R=\mathbf{1}\{p-q>\epsilon\},\qquad
U=\mathbf{1}\{p>\epsilon,\ q<-\epsilon\}.\label{eq:pair}
\end{equation}
The \emph{response} $R$ asks whether the evidence moves the score in the right direction. \emph{Paired success} $U$ asks whether both decisions are right. Without the tolerance, $U$ is the text score of Winoground \citep{winoground} and $R$ is GroupMatch for two items \citep{ttm}. We read them together, because a model can pass $R$ and fail $U$ by weakening its preference for candidate 0 without giving it up. Let $V$ denote two wrong decisions. Without ties,
\begin{equation}
\mathrm{Acc}_{\mathrm{single}}=\tfrac12\bigl(1+\Pr[U=1]-\Pr[V=1]\bigr).\label{eq:identity}
\end{equation}
Single accuracy therefore gives 50\% both to a model that always picks the same candidate and to one that guesses at random, although random guessing would yield 25\% paired successes and 25\% paired reversals.

\subsection{Component Substitution and Score Correction}
\label{sec:repair}

\textbf{Substitution.} To locate a loss we exchange one input and keep the rest. Replacing the forecast by the encoded real endpoint tests whether the score could separate the outcomes at all. Replacing the history by its repeated last frame tests what the forecast adds. Restarting from a real intermediate observation tests whether errors accumulate.

\textbf{Correction.} Suppose a reference input gives the two candidates a score difference $b$. Subtracting its candidate scores from both rows turns the margins into $p-b$ and $q-b$, and both decisions become correct exactly when
\begin{equation}
q+\epsilon<b<p-\epsilon.\label{eq:bound}
\end{equation}
Such an offset exists if and only if $p-q>2\epsilon$. Up to the tolerance, a pair can be repaired by some shared offset precisely when it already responds correctly. The interval depends on the answers, so it is a diagnosis and not a method. A usable correction must obtain $b$ without seeing the other history or either answer. We use the score that each candidate receives when the model sees a history-free input, following content-free calibration for language models \citep{calibrate,surfaceform}. Questions D and F keep a continuous similarity difference and a proper probability score.
\section{Evaluation Setup}
\label{sec:protocol}

\textbf{Data.} The temporal collection holds 1,300 recordings, episodes and storm sequences from 1,073 source groups. Each contributes two disjoint windows, for 2,600 event boundaries. A main panel of 237 records spans all six domains. The other 1,063 records arrived later and serve as a check on choices made earlier. Appendices~\ref{app:data} and~\ref{app:protocols} give sources and full protocols.

\textbf{Cadence and location.} Both tests read the same recordings. For \emph{cadence}, two eight-frame histories end at the same frame with stride $s$ or $2s$, and each must select the four-frame continuation with its own stride. The future is encoded in isolation, so a history cannot change its representation. This measures continuity of the sampling rate, not an alternative physical outcome. For \emph{location}, each of the two windows of a recording must select the $4\times4$ map of visible change computed inside its own future. The predicted map is the change from the last two observed frames to the forecast.

\textbf{Actions and goals.} In PushT \citep{push} we cross two contact paths with two final pusher places. To query the object, both candidate plans park the pusher in one place while the goal image shows the other, so tracking the pusher cannot solve the object question. The pusher query exchanges the roles. In TwoRoom two plans stay fixed while the doorway moves, which reverses the plan that crosses.

\textbf{Models.} We evaluate 36 checkpoints: image encoders, masked predictors, future predictors and action-conditioned models (Appendix~\ref{app:models}). Each receives its supported input and is scored in its native representation. Because interfaces differ, we compare models only within a test that they all support and do not compute a single leaderboard. Cadence, location, PushT and TwoRoom form the core suite for a new model, and the other tests are narrower probes.

\textbf{Statistics.} We average within a recording or simulator start, then within a domain, and weight domains equally. Brackets give 95\% percentile intervals from 10,000 resamples of source groups within domains. They cover neither training variation nor multiple comparisons.
\section{Results}
\label{sec:results}

\subsection{Retain: Rankings Depend on the Question}
\label{sec:retain}

\begin{table}[t]
\tabstyle\footnotesize\setlength{\tabcolsep}{2pt}
\caption{\textbf{Cadence and location for ten predictors.} Paired success on cadence (\%, $\uparrow$) by domain and on average (Avg.) for all 1,300 records, accuracy of single decisions, and share of pairs whose score moves in the right direction (Resp.). Location gives average paired success on the main panel (237 records) and on four later batches (760). Best in bold, second underlined.}
\label{tab:cadence}
\begin{tabular*}{\linewidth}{@{\extracolsep{\fill}}lccccccccccc@{}}
\toprule
&&&&&&&&&&\multicolumn{2}{c}{Location}\\
\cmidrule(l){11-12}
Predictor & Storms & Physics & Robots & Indoor & Games & Driving & Avg. & Single & Resp. & Main & Later\\
\midrule
\multicolumn{12}{@{}l}{\emph{Masked feature prediction}}\\
\quad V-JEPA L~\citep{vj} & \underline{28.2} & 16.2 & \underline{12.5} & \underline{29.2} & \textbf{14.9} & 49.6 & \underline{25.1} & \underline{62.1} & \underline{92.2} & 11.1 & 7.3 \\
\quad V-JEPA 2 L~\citep{vj2} & 26.1 & 12.0 & 10.6 & \textbf{30.1} & \textbf{14.9} & 54.8 & 24.8 & 61.8 & 89.5 & 9.6 & 5.6 \\
\quad V-JEPA 2 g~\citep{vj2} & \textbf{37.1} & \textbf{17.6} & 10.1 & 26.8 & \underline{12.3} & 62.4 & \textbf{27.7} & \textbf{63.6} & 89.1 & 9.1 & 7.3 \\
\quad V-JEPA 2.1 g~\citep{vj21} & 14.9 & 11.6 & 4.9 & 2.9 & 10.6 & 4.1 & 8.2 & 53.8 & \textbf{92.4} & \underline{57.8} & 64.1 \\
\quad V-JEPA 2.1 G~\citep{vj21} & 4.0 & \underline{16.7} & 6.8 & 1.1 & 6.3 & 0.7 & 5.9 & 52.8 & \textbf{92.4} & 46.0 & 60.4 \\
\addlinespace[2pt]
\multicolumn{12}{@{}l}{\emph{Masked pixel prediction}}\\
\quad VideoMAE K400~\citep{mae} & 9.2 & 1.4 & 2.5 & 12.4 & 8.9 & 4.6 & 6.5 & 51.4 & 58.8 & 33.8 & 45.5 \\
\quad VideoMAE SSv2~\citep{mae} & 5.7 & 0.5 & 4.5 & 12.2 & 3.4 & 3.3 & 4.9 & 50.8 & 56.8 & 34.6 & 36.1 \\
\addlinespace[2pt]
\multicolumn{12}{@{}l}{\emph{Future prediction}}\\
\quad DINO-Foresight~\citep{dinof} & 6.3 & 0.5 & 0.4 & 10.4 & 2.9 & 9.6 & 5.0 & 52.4 & 88.8 & 57.6 & 66.9 \\
\quad Latent-Foresight~\citep{latent} & 21.3 & 4.6 & 7.9 & 21.9 & 5.0 & \textbf{76.4} & 22.9 & 61.1 & 87.0 & 49.3 & \underline{68.5} \\
\quad DFoT~\citep{dfot} & 9.2 & 14.4 & \textbf{16.9} & 16.4 & 6.5 & \underline{64.6} & 21.3 & 58.8 & 79.7 & \textbf{72.6} & \textbf{79.9} \\
\midrule
\multicolumn{12}{@{}l}{\emph{Image-change controls}}\\
\quad RGB change & 45.7 & 56.9 & 32.1 & 42.5 & 25.2 & 68.3 & 45.1 & 72.0 & 67.4 & 80.7 & 81.4 \\
\quad Flow magnitude & 28.4 & 50.9 & 37.7 & 28.3 & 18.5 & 76.4 & 40.1 & 67.1 & 57.8 & \na & \na \\
\bottomrule
\end{tabular*}
\end{table}

\textbf{Cadence.} Table~\ref{tab:cadence} reports the shared temporal test. V-JEPA 2 g is the strongest predictor on average at 27.7\%, near the 25\% that independent guessing would give, and no predictor leads in more than two domains. The RGB control, which only compares the size of recent and candidate image changes, reaches 45.1\%. The evidence is thus visible in the pixels, and a high score shows that a forecast keeps the pace of its input, not that it understands the scene. When a simulator holds the sampling rate fixed and changes the physical outcome instead, no predictor passes all four decisions on any of 128 narrow-rail tables (Appendix~\ref{app:temporal}).

\textbf{Beyond the controls.} The predictors still carry evidence that the controls lack. In a post hoc analysis of the pairs that RGB and flow both fail, V-JEPA 2 g answers both questions on 22.1\% and reverses both on 0.9\%. Without information the two rates would be equal, and nine of ten predictors show an excess with intervals above zero. Added to a linear model of the controls and the history-free scores, the ten forecasts gain \ensuremath{+}6.1 points \ensuremath{[3.6,8.6]} on later records. Only DFoT helps alone, and location shows no such excess (Appendix~\ref{app:posthoc}).

\begin{figure}[t]
\centering
\includegraphics[width=\linewidth]{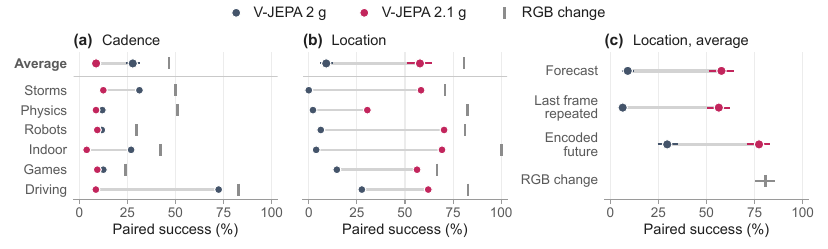}
\caption{\textbf{Two related models swap order between cadence and location under native scores.} Dots show paired success on the main panel, by domain and averaged over six domains. Grey ticks show the RGB control. Panel (c) replaces the forecast with other inputs. Bars are 95\% intervals.}
\label{fig:reversal}
\end{figure}

\textbf{A ranking reversal.} V-JEPA 2 g and 2.1 g accept the same eight observations and predict four frames. Figure~\ref{fig:reversal} shows that 2.1 g loses to 2 g on cadence and wins on location in all six domains. Each of four further batches repeats this (Table~\ref{tab:switch}). Across all ten predictors, 16 of 45 pairs swap on both the main panel and the later batches, each between one of the three older V-JEPA models and another predictor (Table~\ref{tab:cadence}, Appendix~\ref{app:locall}). The rank correlation between the questions is \ensuremath{-0.39} on the main panel, but it is positive among the other seven, so the disagreement comes from one group of models. These ranks use native scores, and Section~\ref{sec:intervene} shows how correction changes them. Action models swap as well, on a test that requires a forecast. On PushT, LeWM beats LeWAM by 50.0 points on object goals and trails it by 18.8 on pusher goals. Post hoc, 10 of 45 model pairs swap this way on both sets of starts, none with a model that receives the pusher state (Appendix~\ref{app:posthoc}).

\textbf{Source of the advantage.} Figure~\ref{fig:reversal}c locates the difference (Table~\ref{tab:location} adds the later batches). When the predictor of 2.1 g receives only a repeated last frame, and the map is still measured from the last two, it reaches 56.4\% on location, compared with 57.8\% for the ordered history. The model 2 g stays at 6.5\% under the same substitution, and even the encoded real future raises it to only 29.6\%. The advantage thus comes from what the representation makes readable under this readout, and the forecast adds only 1.4 points \ensuremath{[-4.6, 7.4]} on this question. Input size does not explain it. At 256 pixels, the input size of 2 g, 2.1 g still leads by 47.6 points \ensuremath{[40.8,54.2]}, and with only its last feature level by 34.3 \ensuremath{[27.6,40.8]}. Location thus ranks encoding more than forecasting, and only DFoT beats its repeated last frame on both panels.

\subsection{Use: Losses Enter with the Forecast}
\label{sec:use}

\begin{figure}[t]
\centering
\includegraphics[width=\linewidth]{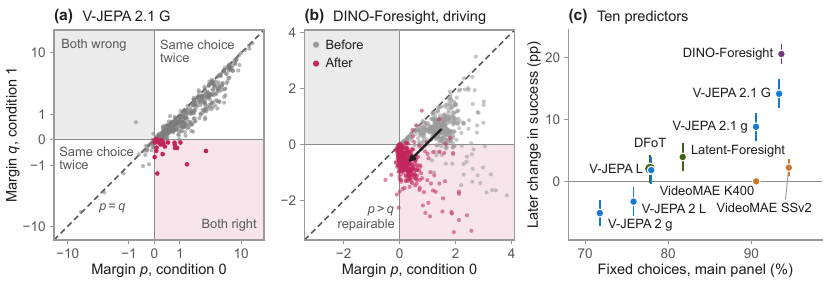}
\caption{\textbf{Scores respond to the evidence, but one choice is often repeated.} Each point is one pair, with margins scaled by the panel's median absolute raw margin. A pair is solved when $p>0>q$, and a shared offset can solve it only if $p>q$. (a)~V-JEPA 2.1 G on 474 main-panel pairs, asinh axes. (b)~DINO-Foresight on 400 later driving pairs, before and after subtracting the static reference (arrow: mean shift). (c)~Fixed-choice rate against later change in success (95\% intervals, colored by family).}
\label{fig:margins}
\end{figure}

\textbf{Response without decision.} On cadence, V-JEPA 2.1 G moves its margin in the right direction on 429 of 474 main-panel pairs and answers both questions on 35. On 407 pairs it chooses the shorter-stride continuation twice. The history is encoded, but a preference overrides it (Figure~\ref{fig:margins}a). The gap is not due to tiny shifts. Counting only those above a quarter of a model's typical margin, all predictors except VideoMAE still respond on 46.4--76.5\% of all pairs (Table~\ref{tab:threshold}). Persistence explains part of the preference. A copy of the last frame prefers the shorter stride on 84.0--96.1\% of pairs, and where it does not, fixed choices of the shorter stride drop for nine of ten predictors (Appendix~\ref{app:posthoc}). Only the VideoMAE models, which respond on fewer than 60\%, differ.

\begin{table}[t]
\tabstyle\small\setlength{\tabcolsep}{2.5pt}
\caption{\textbf{Action consequences with real and predicted endpoints.} Share of comparisons with all paired goals matched (\%, $\uparrow$). Real uses encoded simulator endpoints and Pred.\ forecasts, with their right-direction response (Resp.). Regret ($\downarrow$, 0 best, 1 random) is for choosing among 48 other plans. PushT requires two correct goals and TwoRoom four. Restart forecasts from a real observation at step 15. JEPA-WM and DINO-WM also receive the pusher state. Best forecast in bold, second underlined.}
\label{tab:action}
\begin{tabular*}{\linewidth}{@{\extracolsep{\fill}}lccccccccc@{}}
\toprule
&\multicolumn{4}{c}{PushT object}&\multicolumn{2}{c}{PushT pusher}&\multicolumn{3}{c}{TwoRoom}\\
\cmidrule(lr){2-5}\cmidrule(lr){6-7}\cmidrule(l){8-10}
Model & Real & Pred. & Resp. & Regret & Real & Pred. & Real & Pred. & Restart\\
\midrule
JEPA-WM~\citep{jwm} & 100.0 & \textbf{99.2} & 100.0 & \underline{0.16} & 100.0 & \textbf{100.0} & \na & \na & \na \\
DINO-WM~\citep{dinowm} & 100.0 & \underline{98.8} & 100.0 & \textbf{0.13} & 100.0 & \textbf{100.0} & \na & \na & \na \\
LeWM~\citep{lewm} & 100.0 & 86.7 & 100.0 & 0.39 & 89.1 & 78.1 & 100.0 & 0.0 & 74.6 \\
H-JEPA (L1)~\citep{hjepa} & 100.0 & 79.7 & 99.2 & 0.53 & 91.4 & 83.2 & \na & \na & \na \\
FlexiWorld~\citep{flexi} & 99.2 & 60.5 & 100.0 & 0.55 & 99.6 & 92.6 & 100.0 & 0.4 & 58.6 \\
L$^2$WM~\citep{l2wm} & 100.0 & 56.3 & 97.3 & 0.70 & 91.8 & 89.8 & 100.0 & 0.0 & 67.2 \\
EpiWM & 99.6 & 46.1 & 100.0 & 0.73 & 94.1 & 88.3 & 100.0 & 0.0 & 52.0 \\
INTACT E1~\citep{intact} & 99.2 & 44.5 & 98.4 & 0.71 & 95.7 & 90.6 & 100.0 & 1.2 & 43.8 \\
LeWAM~\citep{lewam} & 95.7 & 36.7 & 98.8 & 0.80 & 99.2 & \underline{96.9} & 100.0 & 0.0 & \textbf{99.2} \\
SALT~\citep{salt} & 95.7 & 14.5 & 71.5 & 0.88 & 96.1 & 96.5 & 100.0 & 0.4 & \underline{77.7} \\
\bottomrule
\end{tabular*}
\end{table}

\textbf{Action consequences.} In Table~\ref{tab:action}, SALT identifies both pusher goals in 96.5\% of comparisons and both object goals in 14.5\%. With encoded real endpoints its object score rises to 95.7\%, so the loss enters with the forecast. The other nine models respond to the object goal on at least 97.3\% of pairs, yet they solve from 36.7\% to 99.2\%. Several solve far fewer on a second set of starts. The object test also tracks choice among many plans. On 512 new goals with 48 candidates each, where following the pusher gives chance, regret orders the ten models almost exactly as paired object success does (Spearman \ensuremath{-0.98}, against \ensuremath{-0.10} for pusher success, Appendix~\ref{app:pool}). Single accuracy on object goals orders them equally well. DINO-WM relies on its extra pusher state and falls to 12.5\% on object goals when the state is replaced by its training mean. TwoRoom forecasts instead lack the evidence. Real endpoints solve every decision, but where the training doorway is paired with a moved one, all seven models solve each of 128 training layouts and at most 2 moved ones.

\textbf{Reuse and risk.} Feeding a V-JEPA 2.1 g forecast back into the predictor lowers endpoint similarity on 455 of 474 windows under both definitions of the target, but for V-JEPA 2 L the average effect changes sign with the definition (Appendix~\ref{app:reuseresults}). For event risk after 30 commands, eight PushT models reach Brier scores of 0.0447--0.0501, against 0.0677 for raw commands and 0.0465 for contact-free pusher dynamics.

\subsection{Repair: Score Correction Helps Selectively}
\label{sec:intervene}

\begin{table}[t]
\tabstyle\footnotesize\setlength{\tabcolsep}{3pt}
\caption{\textbf{Score correction on 1,063 later records.} Each reference was selected on 86 development recordings and then frozen. Fixed is the share of main-panel pairs with a repeated choice. Changes are in points with 95\% source-group intervals. Bold marks gains whose interval excludes zero.}
\label{tab:correction}
\begin{tabular*}{\linewidth}{@{\extracolsep{\fill}}llccccccc@{}}
\toprule
&&&\multicolumn{4}{c}{Paired success}&\multicolumn{2}{c}{Single accuracy}\\
\cmidrule(lr){4-7}\cmidrule(l){8-9}
Predictor & Reference & Fixed & Raw & Corr. & Change & 95\% CI & Change & 95\% CI\\
\midrule
DINO-Foresight & Last frame & 93.6 & 4.9 & 25.5 & {\boldmath\ensuremath{+20.6}} & \ensuremath{[19.0, 22.3]} & {\boldmath\ensuremath{+9.8}} & \ensuremath{[8.8, 10.7]} \\
V-JEPA 2.1 G & Last frame & 93.3 & 6.4 & 20.5 & {\boldmath\ensuremath{+14.2}} & \ensuremath{[11.9, 16.5]} & {\boldmath\ensuremath{+7.0}} & \ensuremath{[5.8, 8.2]} \\
V-JEPA 2.1 g & Last frame & 90.6 & 8.4 & 17.2 & {\boldmath\ensuremath{+8.8}} & \ensuremath{[6.6, 11.1]} & {\boldmath\ensuremath{+4.4}} & \ensuremath{[3.2, 5.5]} \\
Latent-Foresight & Last frame & 81.7 & 24.0 & 27.9 & {\boldmath\ensuremath{+3.9}} & \ensuremath{[1.7, 6.2]} & {\boldmath\ensuremath{+1.4}} & \ensuremath{[0.2, 2.6]} \\
VideoMAE SSv2 & Last frame & 94.5 & 5.3 & 7.5 & {\boldmath\ensuremath{+2.2}} & \ensuremath{[0.8, 3.6]} & \ensuremath{-0.3} & \ensuremath{[-1.3, 0.6]} \\
DFoT & Last frame & 77.8 & 22.0 & 24.0 & \ensuremath{+2.0} & \ensuremath{[-0.3, 4.3]} & \ensuremath{-0.1} & \ensuremath{[-1.3, 1.2]} \\
V-JEPA L & Uniform & 78.0 & 25.9 & 27.8 & \ensuremath{+1.8} & \ensuremath{[-0.4, 4.0]} & \ensuremath{+1.0} & \ensuremath{[-0.2, 2.1]} \\
VideoMAE K400 & None & 90.6 & 6.5 & 6.5 & \na & \na & \na & \na \\
V-JEPA 2 L & Uniform & 75.8 & 25.4 & 22.1 & \ensuremath{-3.3} & \ensuremath{[-5.5, -1.0]} & \ensuremath{-1.2} & \ensuremath{[-2.3, 0.1]} \\
V-JEPA 2 g & Uniform & 71.8 & 28.3 & 23.1 & \ensuremath{-5.1} & \ensuremath{[-7.3, -3.1]} & \ensuremath{-2.4} & \ensuremath{[-3.5, -1.4]} \\
\bottomrule
\end{tabular*}
\end{table}

\textbf{Outcome across predictors.} If failures are fixed preferences, a shared offset should help (Eq.~\ref{eq:bound}). For each predictor we chose among no correction, a repeated last frame and a uniform image on 86 development recordings, then froze the choice. Table~\ref{tab:correction} gives the result on 1,063 later records. Five predictors improve with intervals above zero, led by DINO-Foresight at \ensuremath{+20.6} points, while V-JEPA 2 L and 2 g get worse. Predictors with more fixed choices on the main panel tend to gain more (Figure~\ref{fig:margins}c, Spearman $\rho=0.72$, post hoc over ten predictors). No corrected predictor reaches the RGB control, so correction is a diagnosis, not a competitive method.

\textbf{Effect on the ranking.} V-JEPA 2.1 g responds to cadence as often as 2 g but repeats a choice more often. On later records it trails by 19.9 points with raw scores and by 5.9 with the frozen corrections, partly because these lower 2 g (Table~\ref{tab:fair}). With a last-frame reference scaled by a fitted factor (post hoc) it leads by 4.0 \ensuremath{[1.4,6.5]}. Pairs that swap with location on both sets fall from 16 to 10 and 6. Cadence thus differs mostly by a preference in the score, location by the representation.

\textbf{Specificity of the reference.} For DINO-Foresight in driving, the current last frame solves 314 of 400 pairs, against 38 for another window of the same recording and 36 for frames of other recordings (Appendix~\ref{app:reference}). On PushT the repair fails: subtracting the distance to the start image changes object success by \ensuremath{-3.1} to \ensuremath{-73.0} points.

\begin{table}[t]
\tabstyle\footnotesize\setlength{\tabcolsep}{3pt}
\caption{\textbf{Results across questions and domains.} A--C and E report the share of decisions or pairs matched (\%, $\uparrow$), D the change in cosine similarity when a forecast is reused ($\times100$, $\uparrow$), and F the change in Brier score against event frequency ($\times100$, $\downarrow$). Best value in bold. Other tests are in Tables~\ref{tab:cadence}, \ref{tab:action} and~\ref{tab:risk}. The RGB control is best or tied in 14 of the 25 cells where the three differ.}
\label{tab:cells}
\begin{tabular*}{\linewidth}{@{\extracolsep{\fill}}llcccccc@{}}
\toprule
Question & Model & Storms & Physics & Robots & Indoor & Games & Driving\\
\midrule
A. Camera view & V-JEPA 2 g & \na & 33.0 & 0.0 & \na & {\boldmath\textbf{1.8}} & 93.1 \\
 & V-JEPA 2.1 g & \na & {\boldmath\textbf{45.3}} & 0.0 & \na & 0.8 & {\boldmath\textbf{96.6}} \\
 & RGB & \na & 18.9 & 0.0 & \na & 0.0 & 79.3 \\
\addlinespace[2pt]
B. Location & V-JEPA 2 g & 0.0 & 2.2 & 6.3 & 3.8 & 14.6 & 27.6 \\
 & V-JEPA 2.1 g & 58.3 & 30.4 & 70.3 & 69.2 & 56.3 & 62.1 \\
 & RGB & {\boldmath\textbf{70.8}} & {\boldmath\textbf{82.6}} & {\boldmath\textbf{81.3}} & {\boldmath\textbf{100.0}} & {\boldmath\textbf{66.7}} & {\boldmath\textbf{82.8}} \\
\addlinespace[2pt]
C. Logged change & V-JEPA 2 g & \na & \na & {\boldmath\textbf{54.1}} & 19.0 & 33.3 & {\boldmath\textbf{37.5}} \\
 & V-JEPA 2.1 g & \na & \na & 43.0 & 15.6 & 23.8 & 25.0 \\
 & RGB & \na & \na & 41.1 & {\boldmath\textbf{21.8}} & {\boldmath\textbf{52.4}} & 30.0 \\
\addlinespace[2pt]
D. Reuse & V-JEPA 2 g & \ensuremath{-0.29} & {\boldmath\textbf{\ensuremath{-0.24}}} & {\boldmath\textbf{\ensuremath{-0.30}}} & {\boldmath\textbf{0.17}} & {\boldmath\textbf{\ensuremath{-0.07}}} & {\boldmath\textbf{\ensuremath{-0.04}}} \\
 & V-JEPA 2.1 g & {\boldmath\textbf{\ensuremath{-0.26}}} & \ensuremath{-0.51} & \ensuremath{-0.90} & \ensuremath{-2.63} & \ensuremath{-1.05} & \ensuremath{-1.42} \\
\addlinespace[2pt]
E. Goal swap & V-JEPA 2 g & {\boldmath\textbf{48.5}} & 99.8 & 85.8 & 61.0 & 85.1 & {\boldmath\textbf{82.5}} \\
 & V-JEPA 2.1 g & 42.6 & {\boldmath\textbf{100.0}} & 90.6 & {\boldmath\textbf{62.8}} & {\boldmath\textbf{89.0}} & 81.1 \\
 & RGB & 46.2 & {\boldmath\textbf{100.0}} & {\boldmath\textbf{92.3}} & 48.4 & 86.7 & 81.1 \\
\addlinespace[2pt]
F. Event & V-JEPA 2 g & {\boldmath\textbf{0.2}} & \ensuremath{-0.3} & \ensuremath{-0.7} & {\boldmath\textbf{\ensuremath{-0.4}}} & 0.1 & 0.2 \\
 & V-JEPA 2.1 g & 0.8 & {\boldmath\textbf{\ensuremath{-1.1}}} & \ensuremath{-0.2} & \ensuremath{-0.2} & \ensuremath{-0.1} & {\boldmath\textbf{0.1}} \\
 & RGB & 0.4 & {\boldmath\textbf{\ensuremath{-1.1}}} & {\boldmath\textbf{\ensuremath{-1.1}}} & 0.0 & {\boldmath\textbf{\ensuremath{-0.2}}} & {\boldmath\textbf{0.1}} \\
\bottomrule
\end{tabular*}
\end{table}

\textbf{Results across all questions.} Table~\ref{tab:cells} completes the cells of Table~\ref{tab:coverage} for two predictors, and neither wins throughout. Event readouts stay near the base rate (Appendix~\ref{app:cells}).

\textbf{A diagnostic sequence.} For a new model, first score real outcomes. A failure points to the representation or its distance. Then substitute the forecast. Wrong ordering ($p\le q$) points to missing evidence, and a repeated choice with correct ordering to a preference. Last, test a history-free reference.
\section{Limitations and Responsible Use}
\label{sec:limits}

\jle{} tests released checkpoints with their native scores, and other decoders may recover information that these scores miss. The checkpoints differ in training data, objective and resolution, so the results do not isolate scale or architecture. Cadence can be solved from the regularity of visual change, and location includes camera motion. The ranking reversal holds for native scores and shrinks or changes sign on cadence after correction. It is not established on the 85 recordings where RGB always fails. Logs do not identify counterfactual outcomes. We do not measure closed-loop success or safety, so a good profile does not certify deployment. Archives may overlap with pretraining data.
\section{Conclusion}

\jle{} asks which distinctions survive prediction and which of them a decision can use. With native scores the preferred model changes with the question, most predictors respond to evidence that their decisions ignore, and a history-free reference repairs some predictors and harms others. A single accuracy hides which remedy is needed: a better representation, forecast or score.
\begin{ack}
This work was partially supported by ChatSign Technology, Ltd., the NYUAD Center for Interdisciplinary Data Science \& AI (CIDSAI), funded by Tamkeen under the NYUAD Research Institute Award CG016, and the NYUAD Center for Interacting Urban Networks (CITIES), funded by Tamkeen under the NYUAD Research Institute Award CG001.
The authors declare no competing interests.
\end{ack}
\clearpage
\bibliographystyle{plainnat}
\bibliography{references}
\clearpage
\appendix
\section{Benchmark Data}
\label{app:data}

\subsection{Sources and Independence}
\label{app:sources}

Table~\ref{tab:sets} counts each temporal record once. The main panel provides 237 records from 161 groups. Each of four further batches contains 190 records across five domains, with 614 groups in their union. Physics~101 adds 62 recordings and PushT adds 131 starts. The remaining two panels contribute 96 western North Pacific storms and 14 Atlantic or eastern North Pacific storms. The two windows of a record have disjoint source frames.

\begin{table}[ht]
\tabstyle
\caption{\textbf{Temporal sources.} Counts of records and source groups, with groups taken over the union within a domain. Grouping uses the available metadata and can be coarser than a recording. Games supply many recordings but few independent groups.}
\label{tab:sets}
\begin{tabular*}{\linewidth}{@{\extracolsep{\fill}}llrr@{}}
\toprule
Domain & Source & Records & Groups\\
\midrule
Storms & TC-PRIMED \citep{tc} & 174 & 174\\
Physics & Physics-IQ (46), Physics 101 (62) \citep{piq,mit} & 108 & 108\\
Robots & PushT (195), BridgeData V2 (160) \citep{push,bridge} & 355 & 339\\
Indoor & TUM RGB-D (26), ARKitScenes (200) \citep{tum,arkit} & 226 & 204\\
Games & Minecraft VPT \citep{vpt} & 208 & 19\\
Driving & KITTI (29), Argoverse 2 (200) \citep{kitti,av2} & 229 & 229\\
\midrule
All & & 1,300 & 1,073\\
\bottomrule
\end{tabular*}
\end{table}

\paragraph{Selection.}
Recordings enter in a fixed pseudorandom order or in the order given by their source, provided that their frames are intact, regularly timed and have sufficient image coverage. No model score affects membership. Storm images have irregular timestamps, so we match passes to the target cadence and require the longer interval to span 1.65 to 2.35 times the shorter one.

\paragraph{Source Identity.}
We group Minecraft sessions by the shared prefix of their names, TUM sequences by capture setting, BridgeData V2 episodes by instruction and PushT episodes by initial state. The 200 ARKitScenes visits used for goal comparisons do not occur in the temporal sample. The \href{https://www.nhc.noaa.gov/archive/2022/ep04/ep042022.discus.020.shtml}{National Hurricane Center} identifies AL022022 and EP042022 as the same storm, Bonnie, which also occurs in our pilot. The temporal collection contains 174 distinct storms. Bonnie counts toward the full collection but not toward the 173 storms that are new relative to the pilot. The Physics-IQ setups had also appeared during development, so this source is not a blind test.

\paragraph{Evidence Outside the Temporal Count.}
The synchronized camera comparison also uses RoboCasa \citep{kitchen}. The game interventions use Craftax \citep{craft} and reuse the same maps when the coordinate frame changes. A map counts once regardless of how often we render it. The action comparisons use replayed branches, and the risk test uses recorded control sequences. Neither denominator adds to the temporal sample.

\subsection{Licenses and Redistribution}
\label{app:licenses}

Table~\ref{tab:licenses} lists the terms of every source. Our own annotations, scores and generated inputs use CC BY 4.0, and our code uses the MIT license. Scores computed from KITTI, Argoverse 2 or ARKitScenes recordings are marked for non-commercial use. Third-party observations keep their original terms. For TUM RGB-D we release 19 of 26 recordings and leave out sequences that feature people. A few example frames on the project page do show people from this public source. Inputs that we cannot redistribute must be obtained from the original providers, and the dataset includes the information needed to confirm that a copy matches ours.

\begin{table}[ht]
\tabstyle\footnotesize
\caption{\textbf{Data sources, terms and release status.} Inputs compares the model inputs in the public dataset with those evaluated, over all panels. One recording can supply several inputs. We release every input we generated and every input from four external sources.}
\label{tab:licenses}
\begin{tabular*}{\linewidth}{@{\extracolsep{\fill}}llr@{}}
\toprule
Source and credit & License or terms & Inputs\\
\midrule
\multicolumn{3}{@{}l}{\textit{Redistributed in full}}\\
TC-PRIMED, NOAA and CIRA \citep{tc} & NOAA open data, credit required & 348 / 348\\
Physics-IQ, DeepMind \citep{piq} & CC BY 4.0 & 152 / 152\\
BridgeData V2 \citep{bridge} & CC BY 4.0 & 320 / 320\\
RoboCasa \citep{kitchen} & CC BY 4.0 & 25 / 25\\
Craftax renders \citep{craft} & MIT & 576 / 576\\
PushT branches, JLE & CC BY 4.0, MIT simulator & 960 / 960\\
TwoRoom branches, JLE & CC BY 4.0, MIT simulator & 640 / 640\\
Rails, JLE & CC BY 4.0 & 640 / 640\\
\midrule
\multicolumn{3}{@{}l}{\textit{Redistributed in part}}\\
TUM RGB-D \citep{tum} & CC BY 4.0 & 57 / 78\\
\midrule
\multicolumn{3}{@{}l}{\textit{Not redistributed}}\\
KITTI Tracking \citep{kitti} & CC BY-NC-SA 3.0 & 0 / 116\\
Argoverse 2 \citep{av2} & CC BY-NC-SA 4.0 and terms of use & 0 / 400\\
ARKitScenes, Apple \citep{arkit} & Apple dataset license & 0 / 600\\
Minecraft VPT and BASALT \citep{vpt} & Provider and Minecraft usage terms & 0 / 416\\
Physics 101 \citep{mit} & No general redistribution license found & 0 / 286\\
PushT expert recordings \citep{push} & No verified redistribution grant & 0 / 522\\
\midrule
All & & 3,718 / 6,079\\
\bottomrule
\end{tabular*}
\end{table}

\section{Models and Interfaces}
\label{app:models}

Table~\ref{tab:models} lists all evaluated checkpoints and Table~\ref{tab:weights} gives their public weights. V-JEPA generations count as one method group, as do DINO and DINOv2, the image and video versions of LeJEPA, and LeWM with its EpiWM variant. Weights trained separately for PushT and TwoRoom are separate checkpoints of one method.

\begin{table}[p]
\tabstyle\footnotesize
\caption{\textbf{Evaluated checkpoints.} The 36 checkpoints fall into 19 method groups, listed by the interface used here. Input gives the observed frames and resolution. Training names the pretraining data or, for action-conditioned models, the environment. Letters refer to the questions in Table~\ref{tab:coverage} and include auxiliary readouts. No single interface covers every model, so comparisons stay within an interface.}
\label{tab:models}
\begin{tabular*}{\linewidth}{@{\extracolsep{\fill}}lllll@{}}
\toprule
Method group & Checkpoint & Input & Training & Questions\\
\midrule
\multicolumn{5}{@{}l}{\textit{Masked suffix completion}}\\
V-JEPA~\citep{vj,vj2,vj21} & V-JEPA L & 8 at 224 & VideoMix2M & A--F\\
 & V-JEPA 2 L & 8 at 256 & Large-scale video & A--F\\
 & V-JEPA 2 g & 8 at 256 & Large-scale video & A--F\\
 & V-JEPA 2.1 g & 8 at 384 & Images and video & A--F\\
 & V-JEPA 2.1 G & 8 at 384 & Images and video & A--F\\
VideoMAE~\citep{mae} & VideoMAE B, K400 & 8 at 224 & Kinetics-400 & B\\
 & VideoMAE B, SSv2 & 8 at 224 & Something-Something V2 & B\\
\midrule
\multicolumn{5}{@{}l}{\textit{Autoregressive or generative forecasting}}\\
DINO-Foresight~\citep{dinof} & DINO-Foresight & 4 at 224$\times$448 & Cityscapes & B\\
Latent-Foresight~\citep{latent} & Latent-Foresight & 4 at 224$\times$448 & Cityscapes & B\\
DFoT~\citep{dfot} & DFoT & 5 at 128 & Kinetics-600 & B\\
\midrule
\multicolumn{5}{@{}l}{\textit{Observation encoding only}}\\
V-JEPA & V-JEPA 2.1 B & 1 at 384 & Images and video & A, C, E, F\\
 & V-JEPA 2.1 L & 1 at 384 & Images and video & A, C, E, F\\
DINO~\citep{dino,dinov2} & DINOv2 L & 1 at 224 & LVD-142M & A, C, E, F\\
 & DINO B & 1 at 224 & ImageNet-1K & A, C, E, F\\
iBOT~\citep{ibot} & iBOT B & 1 at 224 & ImageNet-1K & A, C, E, F\\
LeJEPA~\citep{lej,levj} & LeJEPA B & 1 at 224 & ImageNet-1K & A, C, E, F\\
 & LeVJEPA 1.5 L & 1 at 224 & Four video datasets & A, C, E, F\\
I-JEPA~\citep{assran2023ijepa} & I-JEPA H & 1 at 224 & ImageNet-1K & A, C, E, F\\
\midrule
\multicolumn{5}{@{}l}{\textit{Action-conditioned prediction}}\\
LeWM~\citep{lewm} & LeWM & 1 at 224 & PushT & C, E, F\\
 & LeWM & 1 at 224 & TwoRoom & C, E\\
 & EpiWM & 1 at 224 & PushT & C, E, F\\
 & EpiWM & 1 at 224 & TwoRoom & C, E\\
FlexiWorld~\citep{flexi} & FlexiWorld & 1 at 224 & PushT & C, E, F\\
 & FlexiWorld & 1 at 224 & TwoRoom & C, E\\
L$^2$WM~\citep{l2wm} & L$^2$WM & 1 at 224 & PushT & C, E, F\\
 & L$^2$WM & 1 at 224 & TwoRoom & C, E\\
SALT~\citep{salt} & SALT & 1 at 224 & PushT & C, E, F\\
 & SALT & 1 at 224 & TwoRoom & C, E\\
INTACT~\citep{intact} & INTACT E1 & 1 at 224 & PushT & C, E, F\\
 & INTACT E1 & 1 at 224 & TwoRoom & C, E\\
LeWAM~\citep{lewam} & LeWAM & 1 at 202 & PushT & C, E, F\\
 & LeWAM & 1 at 202 & TwoRoom & C, E\\
H-JEPA~\citep{hjepa} & H-JEPA, level 1 & 1 at 224 & PushT & C, E, F\\
DINO-WM~\citep{dinowm} & DINO-WM & 1 at 224, state & PushT & C, E\\
JEPA-WM~\citep{jwm} & JEPA-WM & 1 at 224, state & PushT & C, E\\
RoboJEPA~\citep{roboj} & RoboJEPA 22M & 2 views at 240$\times$320 & Multiple robots & C, E\\
\bottomrule
\end{tabular*}
\end{table}
\begin{table}[p]
\tabstyle\footnotesize
\caption{\textbf{Released weights.} Each row gives the public source and license of an evaluated checkpoint. All weights come from their authors or from public reproductions, and we redistribute none of them.}
\label{tab:weights}
\begin{tabular*}{\linewidth}{@{\extracolsep{\fill}}lll@{}}
\toprule
Checkpoint & Source & License\\
\midrule
V-JEPA L & \path{facebookresearch/jepa} & CC BY-NC 4.0\\
V-JEPA 2 L & \path{facebookresearch/vjepa2} & MIT$^{a}$\\
V-JEPA 2 g & \path{facebookresearch/vjepa2} & MIT$^{a}$\\
V-JEPA 2.1 g & \path{facebookresearch/vjepa2} & MIT$^{a}$\\
V-JEPA 2.1 G & \path{facebookresearch/vjepa2} & MIT$^{a}$\\
VideoMAE B, K400 & \path{MCG-NJU/videomae-base} & CC BY-NC 4.0\\
VideoMAE B, SSv2 & \path{MCG-NJU/videomae-base-ssv2} & CC BY-NC 4.0\\
DINO-Foresight & \path{Sta8is/DINO-Foresight} & MIT\\
Latent-Foresight & \path{Sta8is/Latent-Foresight_cs} & MIT\\
DFoT & \path{kiwhansong/DFoT} & MIT\\
V-JEPA 2.1 B & \path{facebookresearch/vjepa2} & MIT$^{a}$\\
V-JEPA 2.1 L & \path{facebookresearch/vjepa2} & MIT$^{a}$\\
DINOv2 L & \path{facebookresearch/dinov2} & Apache 2.0\\
DINO B & \path{OK-AI/dino-vitb16-pretrain-in1k} & Apache 2.0\\
iBOT B & \path{OK-AI/ibot-vitb16-pretrain-in1k} & Apache 2.0\\
LeJEPA B & \path{OK-AI/lejepa-vitb16-pretrain-in1k} & Apache 2.0\\
LeVJEPA 1.5 L & \path{galilai-group/LeVJEPA-1.5-Large} & CC BY-NC 4.0\\
I-JEPA H & \path{facebook/ijepa_vith14_1k} & CC BY-NC 4.0\\
LeWM, PushT & \path{quentinll/lewm-pusht} & MIT\\
LeWM, TwoRoom & \path{quentinll/lewm-tworooms} & MIT\\
EpiWM, PushT & \path{basilboy/epiwm} & MIT\\
EpiWM, TwoRoom & \path{basilboy/epiwm} & MIT\\
FlexiWorld, PushT & \path{ryanren0330/FlexiWorld} & MIT\\
FlexiWorld, TwoRoom & \path{ryanren0330/FlexiWorld} & MIT\\
L$^2$WM, PushT & \path{greycat111/L2WM-PushT} & Not stated$^{b}$\\
L$^2$WM, TwoRoom & \path{greycat111/L2WM-TwoRoom} & Not stated$^{b}$\\
SALT, PushT & \path{ByDM/salt-pusht} & MIT\\
SALT, TwoRoom & \path{ByDM/salt-tworoom} & MIT\\
INTACT E1, PushT & \path{INTACT-JEPA/INTACT} & MIT\\
INTACT E1, TwoRoom & \path{INTACT-JEPA/INTACT} & MIT\\
LeWAM, PushT & \path{LeWAM/lewam-pusht} & MIT\\
LeWAM, TwoRoom & \path{LeWAM/lewam-tworoom} & MIT\\
H-JEPA, level 1, PushT & \path{jepa-world-models/h-jepa} & MIT\\
DINO-WM, PushT & \path{facebook/jepa-wms} & CC BY-NC 4.0\\
JEPA-WM, PushT & \path{facebook/jepa-wms} & CC BY-NC 4.0\\
RoboJEPA 22M & \path{facebookresearch/robo_jepa} & CC BY-NC-SA 4.0\\
\bottomrule
\end{tabular*}
\par\smallskip\raggedright
$^{a}$Some components of the upstream project use Apache 2.0. $^{b}$The model card gives download and evaluation instructions without a weight license. The code is Apache 2.0.
\end{table}

\paragraph{Masked Prediction.}
For V-JEPA L \citep{vj}, we retain the original 16-frame positional grid, expose the first eight frames, predict the next four and drop the unused positions before attention. V-JEPA 2 L and g \citep{vj2} use 256-pixel inputs. V-JEPA 2.1 g and G \citep{vj21} use the same frames upsampled to 384 pixels, with separate normalization of four feature levels. We compare corresponding tokens by cosine similarity. VideoMAE B \citep{mae} uses either Kinetics-400 or Something-Something V2 weights. We mask the last eight frames and score the first four reconstructed frames by squared error after channel normalization within each space-time patch. Contiguous masking tests transfer of a reconstruction head.

\paragraph{Future Prediction.}
DINO-Foresight \citep{dinof} rolls out four one-step predictions in compressed DINOv2 feature space, using four observations and a smooth L1 cost. Latent-Foresight \citep{latent} uses the same history length, advances a latent state by an Euler step and scores squared error after decoding to normalized features. Both models were trained on driving video, so the other five domains test transfer. DFoT \citep{dfot} conditions on five frames, samples a 12-frame continuation and scores RGB squared error on its first four frames. For the two stochastic models we average costs over three seeds before choosing a candidate.

\paragraph{Frozen Representations.}
For image comparisons we include I-JEPA H, LeVJEPA 1.5 L and DINOv2 L \citep{assran2023ijepa,levj,dinov2}, V-JEPA 2.1 B and L, and three ViT-B/16 models trained for 300 epochs on ImageNet-1K under a common recipe, using DINO, iBOT or LeJEPA \citep{dino,ibot,lej}. Together with the five V-JEPA predictors used as encoders this yields 13 configurations. Video encoders receive a repeated image, 16 copies for LeVJEPA and two for the later V-JEPA models.

\paragraph{Action-Conditioned Prediction.}
The ten PushT systems in Table~\ref{tab:push} include the \href{https://huggingface.co/basilboy/epiwm}{EpiWM} variant of LeWorldModel. All receive one initial image and the command sequence. DINO-WM and JEPA-WM share a frozen DINOv2 image encoder and also receive the state of the pusher. We evaluate only the lowest level of H-JEPA, and only the forward predictors of INTACT and LeWAM. Seven systems supply separate TwoRoom weights. RoboJEPA \citep{roboj} supplies a manipulation head for the kitchen task. These 18 configurations use their released action interfaces. We compare terminal distances within each system.

\paragraph{Motion Controls.}
For RGB change, we measure the mean absolute difference between the last two observations and choose the continuation whose mean change over four steps is closest, including the transition out of the common last frame. For flow we compare mean flow magnitudes from the final observation back to its predecessor and forward to the first candidate image. Unlike the location target, both cadence controls can use the transition across the boundary.

\section{Evaluation Protocols}
\label{app:protocols}

Section~\ref{app:pairs} derives the rule for paired decisions. The six subsections after it follow the rows of Table~\ref{tab:coverage}. Each states what the model observes, which candidates it ranks, how the answer is determined, how we score it, which simple control accompanies it, and what kind of evidence it provides. Table~\ref{tab:hyper} collects the settings.

\begin{table}[ht]
\tabstyle\footnotesize
\caption{\textbf{Evaluation settings.} Values are shared by all models within a test unless a row names a model. Released checkpoints are used without further training.}
\label{tab:hyper}
\begin{tabular*}{\linewidth}{@{\extracolsep{\fill}}ll@{}}
\toprule
Hyperparameter & Value\\
\midrule
\multicolumn{2}{@{}l}{\textit{Temporal windows}}\\
Windows per record & 2, disjoint\\
Observed frames available & 8\\
Candidate frames & 4\\
Cadence strides & $s$ and $2s$\\
Location grid & $4\times4$\\
Location reference & Last two observed frames, repeated twice\\
Reuse blocks & Three blocks of 4 frames\\
\midrule
\multicolumn{2}{@{}l}{\textit{Scoring}}\\
Tolerance, video and image tests & $10^{-6}$\\
Tolerance, action costs & $10^{-7}$ of the largest real-endpoint cost\\
Smooth L1 transition, DINO-Foresight & 0.1\\
Sampling steps, DFoT & 50 DDIM steps, $\eta=0$\\
Sampling steps, Latent-Foresight & 1 Euler step per frame\\
Seeds, DFoT and Latent-Foresight & 3072--3074\\
Seeds, nine-draw test & 3072--3080\\
\midrule
\multicolumn{2}{@{}l}{\textit{Actions}}\\
Horizon and command block & 25 and 5 commands\\
Shared contact prefix, PushT & 15 commands\\
Contact offsets, PushT & 2, 4, 8, 16, 32 simulator units\\
Success radius, TwoRoom & 16 simulator units\\
\midrule
\multicolumn{2}{@{}l}{\textit{Goals}}\\
Frames per recording, overlap test & 40\\
Minimum overlap, better view & 0.3\\
Minimum overlap difference & 0.2\\
Minimum comparisons per recording & 30\\
\midrule
\multicolumn{2}{@{}l}{\textit{Conditional risk}}\\
Support and query sequences & 50 and 51 per start\\
Observed commands & 5, 15, 30\\
Nearest neighbors & 10\\
Event & Object displacement of at least 8 units at step 30\\
\midrule
\multicolumn{2}{@{}l}{\textit{Statistics}}\\
Bootstrap draws & 10,000\\
Resampling unit & Source group within domain\\
Domain weights & Equal\\
Minimum groups for an interval & 5\\
\bottomrule
\end{tabular*}
\end{table}

\subsection{Paired Decisions and Shared Offsets}
\label{app:pairs}
For two untied decisions, a pair contributes two, one or zero correct answers. These cases have probabilities $\Pr(U)$, $1-\Pr(U)-\Pr(V)$ and $\Pr(V)$, which gives Eq.~\ref{eq:identity} after division by two. For a shared correction, the two strict inequalities are $p-b>\epsilon$ and $q-b<-\epsilon$. Intersecting them gives Eq.~\ref{eq:bound}. The interval is nonempty exactly when $p-q>2\epsilon$. A response $p-q$ between $\epsilon$ and $2\epsilon$ therefore points in the right direction without admitting a common offset.

\subsection{State Discrimination}
\label{app:state}
\textit{Input.} One image, encoded without prediction.
\textit{Candidates.} Two images of different states. Both come from the original camera or both from a second camera.
\textit{Ground truth.} Synchronized capture for KITTI, Physics-IQ and Physics~101, and simulator state for RoboCasa and Craftax.
\textit{Score.} Squared distance between normalized patch tokens. Both reference states must select their match.
\textit{Control.} RGB distance, and the same comparison within one camera.
\textit{Evidence.} Direct for robots, games and driving. Physics relies on synchronization as a proxy for state.

For storms and indoor video we use coordinate conflicts, in which the nearest neighbor of a frame depends on the measurement. Examples are wind speed and distance to land, or translation and rotation. Each contrast must exceed a floor for that measurement, such as 10 knots of wind or 5 cm of camera translation. The outcome is a preference and has no correct direction.

\subsection{History}
\label{app:history}
\textit{Input.} Up to eight observations that end in a shared final frame, sampled at stride $s$ or $2s$.
\textit{Candidates.} The two four-frame continuations at the same strides, encoded without the history.
\textit{Ground truth.} The stride of the history.
\textit{Score.} The native similarity or cost of each model. Both histories must select their continuation.
\textit{Control.} RGB change and flow magnitude.
\textit{Evidence.} Direct for continuity of the sampling rate. Storm clocks are irregular and provide a proxy.

The location test uses native-rate histories and compares a $4\times4$ map of predicted change with maps of RGB change inside each future. Its controls carry forward recent RGB change or replace the history by its last frame. The second control changes only the input of the predictor. The change map is still measured from the last two observed frames, so some recent motion remains. Section~\ref{app:temporal} adds a simulated test in which the sampling rate never changes.

\subsection{Action Consequences}
\label{app:actions}
\textit{Input.} One initial image and 25 commands.
\textit{Candidates.} Executed plans from the same start. PushT crosses two contact paths with two final pusher positions, and TwoRoom applies two plans to two doorway positions.
\textit{Ground truth.} Simulator replay.
\textit{Score.} Squared feature distance between the predicted final state and a goal image from a different branch.
\textit{Control.} Encoded real endpoints, a restart from a real observation at step 15, and a copy of that observation.
\textit{Evidence.} Direct in the two simulators.

Logs support a weaker comparison of directions of change on disjoint transitions. Control inputs are available in the robot and game logs. Measured vehicle or camera motion provides only an observational proxy. In Physics~101 the ramp setting can be visible before the interaction, so we treat that comparison as a shortcut check.

\subsection{Prediction Reuse}
\label{app:reuse}
\textit{Input.} The first of three consecutive four-frame blocks.
\textit{Candidates.} None. We compare a direct prediction of the third block with a prediction that first appends the model's own forecast of the second.
\textit{Ground truth.} The observed third block, encoded with its prefix or in isolation.
\textit{Score.} Difference in cosine similarity over all valid tokens, averaged over the two windows of a record.
\textit{Control.} A restart from the real second block, and a copy of its last observations.
\textit{Evidence.} Direct in all six domains, for the released heads under this feedback rule.

\subsection{Goal Choice}
\label{app:goals}
\textit{Input.} A goal image and two candidate images or plans.
\textit{Candidates.} Fixed while the goal changes. Goals and candidates are always distinct images.
\textit{Ground truth.} Measured position, view overlap from depth and pose, or simulator state.
\textit{Score.} Squared feature distance. The model must switch its choice when the goal switches. The overlap test scores single comparisons.
\textit{Control.} RGB distance, and the candidate nearest in time.
\textit{Evidence.} Direct in all six domains.

\subsection{Conditional Risk}
\label{app:risk}
\textit{Input.} One initial image and the first 5, 15 or 30 commands of a recorded sequence.
\textit{Candidates.} None. The output is the probability that the object moves at least eight units by step 30.
\textit{Ground truth.} The recorded outcome of each of 51 query sequences per start.
\textit{Score.} Brier score, averaged over queries and then over starts.
\textit{Control.} The event frequency in the support set, neighbors by raw commands, and neighbors by five simple summaries of the commands.
\textit{Evidence.} Direct for robots under the recorded behavior distribution. The other domains use the proxy below.

All 101 sequences for a start share the same initial simulator coordinates. A single support image represents each start, which prevents small rendering differences from identifying a query. For each prefix length, let $r$ count positive events among the ten nearest support predictions under mean squared feature distance. We predict $(r+0.5)/11$. The frequency control uses all 50 support outcomes and denominator 51. Support and query episodes are disjoint, although upstream training may have used these records.

\paragraph{Event Readouts on Logs.}
On logs we predict a domain event from features of the past. The events are 10 knots of wind change, eight units of object translation, 5 cm of camera translation or four degrees of rotation, one block of avatar motion, or a vehicle speed change of 0.5 m/s. The physics proxy uses a mean absolute intensity change of two levels over the visible area. We hold out each source group in turn. On the others, we split examples at the median feature distance from the last observation to the seven preceding frames and smooth the event frequency in each half with a Jeffreys prior. This tests information about a future event in observed motion. In games we also report the number of hidden branches by design.

\section{Additional Results}
\label{app:results}

\subsection{Checkpoint Choice on a New Source}
\label{app:transfer}
We maximize development accuracy separately for each question using equal domain weights. Tied maxima within $10^{-12}$ receive equal weight. The test includes 96 western North Pacific storms, 62 Physics~101 records, 131 new PushT starts, 200 ARKitScenes visits, 124 game sessions from 14 prefixes absent from the main panel and 200 Argoverse~2 logs. This subset overlaps the four transfer batches, so the two comparisons are dependent. We developed this analysis after examining some supplemental results, and fixed the selection rule before inspecting the three candidates' scores on the western Pacific storms. On that subset alone, matching the selection question changes cadence and location success by 22.9 and 41.7 points. Over all 813 additional recordings, selecting among three V-JEPA checkpoints with the matching question instead of the other one gains 19.2 points on cadence \ensuremath{[16.4, 22.0]} and 43.3 on location \ensuremath{[38.9, 47.5]}. These intervals condition on the development choices.

\subsection{Temporal Decisions}
\label{app:temporal}

Table~\ref{tab:bybatch} gives the cadence decisions of every predictor in every panel.

\begin{table}[ht]
\tabstyle
\caption{\textbf{Paired cadence successes by panel.} Raw counts, with the number of pairs in the first row. M is the main panel, P Physics~101, T the PushT extension, 1--4 the five-domain batches, W the western Pacific storms and A the final storm panel including Bonnie. Panels differ in domain mix, so sums across columns are not domain-balanced rates.}
\label{tab:bybatch}
\begin{tabular*}{\linewidth}{@{\extracolsep{\fill}}lrrrrrrrrr@{}}
\toprule
Predictor & M & P & T & 1 & 2 & 3 & 4 & W & A\\
Pairs & 474 &124&262&380&380&380&380&192&28\\
\midrule
V-JEPA L & 88 & 22 & 48 & 102 & 97 & 107 & 121 & 50 & 8 \\
V-JEPA 2 L & 92 & 18 & 41 & 107 & 100 & 122 & 108 & 44 & 9 \\
V-JEPA 2 g & 109 & 27 & 30 & 111 & 112 & 115 & 108 & 73 & 12 \\
V-JEPA 2.1 g & 42 & 17 & 20 & 25 & 13 & 25 & 13 & 29 & 4 \\
V-JEPA 2.1 G & 35 & 27 & 28 & 5 & 9 & 14 & 5 & 9 & 0 \\
VideoMAE K400 & 22 & 0 & 0 & 42 & 27 & 31 & 26 & 15 & 4 \\
VideoMAE SSv2 & 11 & 1 & 0 & 27 & 32 & 26 & 28 & 10 & 2 \\
DINO-Foresight & 21 & 1 & 0 & 28 & 20 & 19 & 26 & 14 & 0 \\
DFoT & 89 & 23 & 59 & 108 & 98 & 90 & 95 & 13 & 5 \\
Latent-Foresight & 67 & 9 & 31 & 113 & 112 & 111 & 119 & 44 & 4 \\
\bottomrule
\end{tabular*}
\end{table}

\begin{table}[t]
\tabstyle
\caption{\textbf{Cadence matching.} For the 474 main-panel pairs, Single and Response are percentages, Fixed is the count choosing the shorter stride twice, and Both counts two correct answers. The final column reports domain-balanced paired success (\%) over 1,300 recordings. Both stochastic predictors use three draws per history and rank by mean cost.}
\label{tab:rate}
\begin{tabular*}{\linewidth}{@{\extracolsep{\fill}}lrrrrrr@{}}
\toprule
& & \multicolumn{4}{c}{Main panel} & Full set\\
\cmidrule(lr){3-6}\cmidrule(l){7-7}
Predictor & Frames & Single & Response & Fixed & Both \up & All \up\\
\midrule
V-JEPA L & 8 & 58.9 & 89.2 & 278 & 88 & 25.1 \\
V-JEPA 2 L & 8 & 59.2 & 83.8 & 279 & 92 & 24.8 \\
V-JEPA 2 g & 8 & 61.2 & 84.4 & 250 & 109 & 27.7 \\
V-JEPA 2.1 g & 8 & 53.9 & 88.0 & 380 & 42 & 8.2 \\
V-JEPA 2.1 G & 8 & 53.5 & 90.5 & 407 & 35 & 5.9 \\
VideoMAE K400 & 8 & 50.6 & 56.3 & 242 & 22 & 6.5 \\
VideoMAE SSv2 & 8 & 50.1 & 53.8 & 233 & 11 & 4.9 \\
DINO-Foresight & 4 & 52.1 & 87.6 & 443 & 21 & 5.0 \\
DFoT & 5 & 57.1 & 77.6 & 336 & 89 & 21.3 \\
Latent-Foresight & 4 & 56.8 & 85.4 & 386 & 67 & 22.9 \\
\midrule
RGB change & 2 &71.2&62.2&145&202&45.1\\
Flow magnitude & 2 &67.3&56.5&158&197&40.1\\
\bottomrule
\end{tabular*}
\end{table}
\begin{table}[t]
\tabstyle
\caption{\textbf{Changing the question reverses the ordering.} Entries are domain-balanced paired success (\%). Differences are 2.1 g minus 2 g in percentage points with 95\% source-group intervals. The location test contributes one pair per recording, the cadence test two.}
\label{tab:switch}
\begin{tabular*}{\linewidth}{@{\extracolsep{\fill}}llrrrr@{}}
\toprule
Panel & Question & 2 g \up & 2.1 g \up & Difference & Interval\\
\midrule
Six domains & Cadence &27.8&8.7&$-$19.1&\ensuremath{[-23.4, -14.5]}\\
237 records & Location &9.1&57.8&$+$48.7&\ensuremath{[40.8, 56.2]}\\
\midrule
Five domains & Cadence &28.9&6.9&$-$22.1&\ensuremath{[-25.6, -18.7]}\\
760 records & Location &7.3&64.1&$+$56.8&\ensuremath{[52.4, 61.0]}\\
\bottomrule
\end{tabular*}
\end{table}

\paragraph{Main-Panel Decisions.} RGB change responds on fewer pairs than most predictors because its margin saturates. When both histories change faster, or both slower, than the two candidates, their margins are equal. This happens on 36.3\% of main-panel pairs, and only 1.5\% respond in the wrong direction. Ties count as wrong. Among the predictors they are common only for DFoT, at 3.1\% of decisions.
Table~\ref{tab:rate} gives the counts behind the response analysis in Section~\ref{sec:use}. Equal single accuracy can hide different behavior. On 52 indoor pairs V-JEPA 2.1 G makes a fixed choice every time. VideoMAE trained on Kinetics gets both decisions right on 5 pairs, both wrong on 5, and repeats one choice on the remaining 42. Both models score 50\% on individual questions.

\paragraph{Cadence and Location Across Panels.}
Table~\ref{tab:switch} gives the scores and intervals for V-JEPA 2 g and 2.1 g on the main panel and on the four later batches, which cover five domains. The cadence test contributes two pairs per recording and the location test one. The two tests also differ in readout and candidate construction, so the reversal measures how the preferred checkpoint depends on the whole question. In the selection experiment, the scores of the matching checkpoint are 28.4\% on cadence and 53.4\% on location. The RGB controls reach 46.3\% and 77.3\%.

\paragraph{Alternative Physical Continuations.}
To remove the change in frame rate, we simulate two disks on each of 128 tables. One disk follows a fixed path. The other approaches a pair of rails with two transverse speeds and either sign. All four histories have the same sampling rate and the same last image. With narrow rails, the faster disk bounces and the slower disk misses the rails. We set the speeds so that the same two endpoint images are correct under opposite incoming directions at the two speeds. With wide rails neither disk bounces. We score four copies of each endpoint, then score the actual four-frame trajectory with the same forecast. A table passes only if both directions at both speeds are correct.

V-JEPA 2 g passes 88 tables with wide rails and 0 with narrow rails (Table~\ref{tab:rail}). For V-JEPA 2.1 G, neither layout yields a four-way success with repeated endpoints. On narrow rails, presenting the actual paths instead raises the count to 17. The candidate sequence can therefore change the verdict when the histories stay the same. The wide layout also changes the fast endpoints. It checks free motion without isolating the causal effect of a rail in the image.

\begin{table}[ht]
\tabstyle
\caption{\textbf{Simulated disks at a fixed sampling rate.} Number of tables, out of 128, that pass both directions at a given speed or all four decisions. Only the last column uses complete trajectories as candidates. No predictor passes all four decisions with narrow rails and repeated endpoints.}
\label{tab:rail}
\begin{tabular*}{\linewidth}{@{\extracolsep{\fill}}lrrrrr@{}}
\toprule
& Wide &\multicolumn{4}{c}{Narrow rails}\\
\cmidrule(lr){3-6}
Predictor & All four & Slow pair & Fast pair & All four & Trajectory\\
\midrule
V-JEPA L & 48 & 48 & 0 & 0 & 0 \\
V-JEPA 2 L & 15 & 35 & 0 & 0 & 0 \\
V-JEPA 2 g & 88 & 65 & 0 & 0 & 0 \\
V-JEPA 2.1 g & 5 & 16 & 0 & 0 & 4 \\
V-JEPA 2.1 G & 0 & 9 & 0 & 0 & 17 \\
VideoMAE K400 & 0 & 3 & 3 & 0 & 0 \\
VideoMAE SSv2 & 0 & 1 & 3 & 0 & 0 \\
DINO-Foresight & 0 & 0 & 33 & 0 & 0 \\
\bottomrule
\end{tabular*}
\end{table}

\paragraph{Sampling Stability.}
For DFoT and Latent-Foresight, every history reuses the same random seeds. We either rank candidates by average cost or require both correct choices on every draw. On the main panel the domain-balanced advantage of DFoT over Latent-Foresight is 2.80 points (\ensuremath{[-1.79, 7.18]}) by average cost and \ensuremath{-8.70} (\ensuremath{[-12.66, -4.87]}) by unanimity. On the first transfer batch Latent-Foresight leads by raw count under both rules (Table~\ref{tab:seed}). Across the 2,600 pairs in all nine panels, the three-draw mean yields 580 successes for DFoT and 610 for Latent-Foresight. Requiring success on all three draws leaves 273 and 569. These are raw counts, so large domains contribute more than in Table~\ref{tab:rate}. Nine draws on the second batch show the same contrast. The comparison describes the stability of a decision across samples. It does not measure whether the samples represent the true distribution of future outcomes.

\begin{table}[ht]
\tabstyle
\caption{\textbf{Decision stability across random draws.} Main and batch 1 show counts over 474 and 380 pairs using three draws. Batch 2 gives domain-balanced percentages over 380 pairs using nine draws. Mean ranks by average cost, and All requires every draw to succeed. The stricter rule removes far more successes from DFoT than from Latent-Foresight.}
\label{tab:seed}
\begin{tabular*}{\linewidth}{@{\extracolsep{\fill}}lrrrrrr@{}}
\toprule
&\multicolumn{2}{c}{Main}&\multicolumn{2}{c}{Batch 1}&\multicolumn{2}{c}{Batch 2 (\%)}\\
\cmidrule(lr){2-3}\cmidrule(lr){4-5}\cmidrule(l){6-7}
Predictor & Mean & All & Mean & All & Mean & All\\
\midrule
DFoT & 89 & 35 & 108 & 64 & 19.8 & 6.0\\
Latent-Foresight & 67 & 63 & 113 & 108 & 26.9 & 23.3\\
\bottomrule
\end{tabular*}
\end{table}

\subsection{Prediction Reuse Results}
\label{app:reuseresults}

\begin{table}[t]
\tabstyle
\caption{\textbf{Reusing a prediction.} Scores are changes in cosine similarity relative to a direct jump ($\uparrow$), averaged equally over domains. Counts are windows worse with feedback ($\downarrow$) out of 474. Both requires a loss under both target definitions. The final column uses isolated endpoints on the full collection.}
\label{tab:reuse}
\begin{tabular*}{\linewidth}{@{\extracolsep{\fill}}lrrrrr@{}}
\toprule
&\multicolumn{2}{c}{Main score change}&\multicolumn{2}{c}{Worse windows}&Full set\\
\cmidrule(lr){2-3}\cmidrule(lr){4-5}\cmidrule(l){6-6}
Predictor & Full clip & Isolated & Isolated & Both & Change\\
\midrule
V-JEPA L & \ensuremath{-0.0027} & \ensuremath{-0.0005} & 274 & 274 & \ensuremath{-0.0006} \\
V-JEPA 2 L & \ensuremath{-0.0008} & 0.0046 & 96 & 81 & 0.0055 \\
V-JEPA 2 g & \ensuremath{-0.0014} & \ensuremath{-0.0006} & 290 & 265 & \ensuremath{-0.0013} \\
V-JEPA 2.1 g & \ensuremath{-0.0091} & \ensuremath{-0.0084} & 455 & 455 & \ensuremath{-0.0113} \\
V-JEPA 2.1 G & \ensuremath{-0.0120} & \ensuremath{-0.0120} & 464 & 464 & \ensuremath{-0.0152} \\
\bottomrule
\end{tabular*}
\end{table}

Table~\ref{tab:reuse} compares a direct jump with feeding back the predicted middle block. The definition of the target changes the conclusion for V-JEPA 2 L. Its average difference switches sign, and 159 windows change from worse to better with the isolated target. For 2.1 g, 455 of 474 windows deteriorate under both definitions, and for 2.1 G 464 do so with the isolated target. A real middle block is an informative control, but it also makes its last observations available for copying. On the main panel a restart with 2.1 g trails this copy by 0.0070 in cosine similarity. On the five-domain replication it exceeds the copy by 0.0218.

\subsection{Reference Specificity}
\label{app:reference}

\begin{table}[t]
\tabstyle
\caption{\textbf{Reference specificity for DINO-Foresight.} Counts of correct pairs over four batches ($\uparrow$). The first batch contributes 100 pairs per row. The four-batch totals include that batch. Other uses a different window from the same recording. Donors averages costs over frames from three other groups of the same source, matched in clock and duration.}
\label{tab:cal}
\begin{tabular*}{\linewidth}{@{\extracolsep{\fill}}llrrrrrr@{}}
\toprule
Source & Pairs & Raw & Last image & Other & Donors & RGB & Flow\\
\midrule
Argoverse 2 & 100 &13&85&11&11&69&75\\
ARKitScenes & 100 &10&34&11&8&46&31\\
\midrule
Argoverse 2 &400&41&314&38&36&265&312\\
ARKitScenes &400&36&139&38&32&170&110\\
\bottomrule
\end{tabular*}
\end{table}

Table~\ref{tab:cal} varies the reference while the candidates and the original forecasts stay fixed. Every reference scores the current candidates. On the main panel 415 DINO-Foresight pairs admit some shared offset and 21 pass without one. The selected reference recovers 79 and loses 8. On the first transfer batch the current image improves both paired and single accuracy over both mismatched references in driving and indoor video, and the other three batches reproduce these directions. In the first game batch the current image passes 5 pairs and the other window 6. Across all driving batches the corrected score and the flow control differ by only 2 successful pairs, yet 65 pass only with the corrected score and 63 only with flow. In indoor video, recent RGB change still leads.

\paragraph{Registration in Craftax.}
Moving the avatar translates the map on screen. We hide the inventory and estimate this translation from a shared observation prefix. On 192 maps, registering the same crop raises V-JEPA 2.1 g wood-state matching from 0.8\% to 100.0\%, and reversing the shift gives 1.6\%. The same idea has a much narrower reach on camera pairs. A transform fitted and checked on earlier frames passes the geometric checks in only 40 of 146 cases. Among the accepted cases it helps V-JEPA 2 g on KITTI and hurts it on Physics-IQ.

\subsection{Location for Ten Predictors}
\label{app:locall}
We added the seven remaining predictors after the main results and fixed one rule for all of them before reading their scores. The change map is the distance between the forecast and the last two observed frames repeated, in the space and with the distance that already score cadence for that model. It is averaged over time and over a $4\times4$ grid. The two stochastic models average their maps over the three cadence seeds.

\begin{table}[ht]
\tabstyle\footnotesize\setlength{\tabcolsep}{2pt}
\caption{\textbf{Cadence and location on the same records.} Domain-balanced paired success (\%, $\uparrow$) on cadence (Cad.), and on location with a repeated last frame (Still), the forecast (Pred., with its 95\% interval) and the encoded real future (Real). Rev.\ is the share of records with both matches wrong ($\downarrow$).}
\label{tab:locall}
\begin{tabular*}{\linewidth}{@{\extracolsep{\fill}}lcccccccccccc@{}}
\toprule
&\multicolumn{6}{c}{Main panel}&\multicolumn{6}{c}{Four later batches}\\
\cmidrule(lr){2-7}\cmidrule(l){8-13}
Predictor & Cad. & Still & Pred. & 95\% CI & Real & Rev. & Cad. & Still & Pred. & 95\% CI & Real & Rev.\\
\midrule
V-JEPA L & 21.4 & 11.5 & 11.1 & \ensuremath{[7.5,15.0]} & 39.2 & 8.6 & 27.5 & 12.0 & 7.3 & \ensuremath{[5.8,8.9]} & 29.7 & 12.7 \\
V-JEPA 2 L & 23.4 & 7.1 & 9.6 & \ensuremath{[5.5,14.5]} & 34.9 & 22.9 & 27.7 & 4.8 & 5.6 & \ensuremath{[4.3,7.0]} & 36.5 & 30.3 \\
V-JEPA 2 g & 27.8 & 6.5 & 9.1 & \ensuremath{[5.9,12.5]} & 29.6 & 22.1 & 28.9 & 6.8 & 7.3 & \ensuremath{[5.8,8.8]} & 37.8 & 25.3 \\
V-JEPA 2.1 g & 8.7 & 56.4 & 57.8 & \ensuremath{[51.1,64.2]} & 77.3 & 3.5 & 6.9 & 61.3 & 64.1 & \ensuremath{[60.0,67.9]} & 86.2 & 3.5 \\
V-JEPA 2.1 G & 6.3 & 48.7 & 46.0 & \ensuremath{[39.1,52.8]} & 73.0 & 2.5 & 2.4 & 55.4 & 60.4 & \ensuremath{[56.4,64.1]} & 83.3 & 4.0 \\
VideoMAE K400 & 5.6 & 35.5 & 33.8 & \ensuremath{[27.1,40.2]} & 68.3 & 7.1 & 8.9 & 42.3 & 45.5 & \ensuremath{[41.3,49.8]} & 68.9 & 9.1 \\
VideoMAE SSv2 & 3.3 & 35.4 & 34.6 & \ensuremath{[29.3,40.3]} & 68.3 & 9.7 & 7.2 & 34.8 & 36.1 & \ensuremath{[32.4,39.8]} & 68.9 & 7.4 \\
DINO-Foresight & 6.3 & 60.6 & 57.6 & \ensuremath{[51.6,63.8]} & 76.0 & 2.8 & 5.6 & 72.2 & 66.9 & \ensuremath{[63.0,70.7]} & 86.1 & 2.0 \\
DFoT & 20.6 & 62.0 & 72.6 & \ensuremath{[68.2,76.9]} & 87.8 & 1.4 & 22.1 & 74.9 & 79.9 & \ensuremath{[77.3,82.5]} & 91.6 & 2.0 \\
Latent-Foresight & 17.8 & 45.4 & 49.3 & \ensuremath{[43.0,55.7]} & 76.4 & 3.1 & 27.1 & 65.0 & 68.5 & \ensuremath{[64.5,72.2]} & 85.5 & 3.3 \\
\bottomrule
\end{tabular*}
\end{table}
\begin{table}[ht]
\tabstyle\small\setlength{\tabcolsep}{3pt}
\caption{\textbf{Component substitution on location.} Domain-balanced share of recordings with both matches correct (\%, $\uparrow$) when the predicted map comes from a repeated last frame (Still), a shuffled history (Shuf.), the ordered history (Pred.) or the encoded real future (Real). Rev.\ is the share with both matches wrong under the ordered history ($\downarrow$). Carrying RGB change forward gives 80.7\% and 81.4\%. All maps are measured from the last two observed frames. History order adds little for any model.}
\label{tab:location}
\begin{tabular*}{\linewidth}{@{\extracolsep{\fill}}lcccccccccc@{}}
\toprule
&\multicolumn{5}{c}{Main panel (237 records)}&\multicolumn{5}{c}{Four later batches (760 records)}\\
\cmidrule(lr){2-6}\cmidrule(l){7-11}
Predictor & Still & Shuf. & Pred. & Real & Rev. & Still & Shuf. & Pred. & Real & Rev.\\
\midrule
V-JEPA 2 L~\citep{vj2} & 7.1 & 6.4 & 9.6 & 34.9 & 22.9 & 4.8 & 4.0 & 5.6 & 36.5 & 30.3 \\
V-JEPA 2 g~\citep{vj2} & 6.5 & 6.7 & 9.1 & 29.6 & 22.1 & 6.8 & 4.9 & 7.3 & 37.8 & 25.3 \\
V-JEPA 2.1 g~\citep{vj21} & 56.4 & 55.6 & 57.8 & 77.3 & 3.5 & 61.3 & 62.7 & 64.1 & 86.2 & 3.5 \\
\bottomrule
\end{tabular*}
\end{table}

\paragraph{Ranking Swaps.}
A pair of models swaps when its cadence and location differences have opposite signs and both 95\% intervals exclude zero. Of 45 pairs, 19 swap on the main panel, 22 on the later batches and 16 on both, while 7 keep the same order on both. The rank correlation between the two questions is \ensuremath{-0.39} \ensuremath{[-0.50,-0.19]} and \ensuremath{-0.52} \ensuremath{[-0.58,-0.21]}. All repeated swaps involve V-JEPA L, V-JEPA 2 L or V-JEPA 2 g. In a check made after seeing this, removing the three models turns the correlation positive (0.79 \ensuremath{[0.39,0.89]} and 0.39 \ensuremath{[0.18,0.64]}). The result is one split between older V-JEPA models and the rest, and not a general lack of agreement between the questions.

\paragraph{Role of the Forecast.}
Location success follows the score of the repeated last frame almost exactly (rank correlation 0.96 and 0.99). DFoT alone gains from its forecast on both panels, by \ensuremath{+}10.6 \ensuremath{[5.8,15.5]} and \ensuremath{+}5.1 \ensuremath{[2.7,7.5]} points. The models are scored in different output spaces. DFoT predicts pixels, which are closest to the target map, so levels should not be compared across families. No predictor exceeds the RGB control.

\paragraph{Input Size.}
V-JEPA 2.1 g reads the 256-pixel frames upsampled to 384 pixels, which gives it more tokens than V-JEPA 2 g. We ran the same checkpoint on the frames without upsampling, with the plan fixed before the run. Its location success is 56.7\% on the main panel and 66.7\% on the later batches, \ensuremath{+}47.6 \ensuremath{[40.8,54.2]} and \ensuremath{+}59.4 \ensuremath{[55.1,63.6]} points above V-JEPA 2 g. On cadence it stays \ensuremath{-17.3} \ensuremath{[-22.0,-12.6]} and \ensuremath{-22.6} \ensuremath{[-25.9,-19.5]} points from V-JEPA 2 g. The reversal therefore does not depend on the larger input. The change from 384 to 256 pixels is \ensuremath{-1.1} \ensuremath{[-7.6,5.5]} and \ensuremath{+}2.6 \ensuremath{[-0.7,5.9]} points on location. It also changes the token count and the range of position coordinates, so it does not isolate either.

\subsection{Post Hoc Analyses of Stored Scores}
\label{app:posthoc}
We ran these analyses after the main results were known, using stored scores only. The rules were written down before each analysis, except where noted. Intervals use the same source-group bootstrap and are not adjusted for multiple comparisons.

\begin{table}[ht]
\tabstyle\scriptsize\setlength{\tabcolsep}{2.5pt}
\caption{\textbf{Post hoc cadence analyses.} Controls fail: pairs that RGB and flow both miss, with both answers right ($U$), both wrong ($V$) and their difference. Last-frame copy: share of pairs on which the copy prefers the shorter stride, then the share of fixed choices of the shorter stride where the copy agrees (Yes) or disagrees (No). Scaled reference: factor $\beta$, corrected paired success and its change on 1,063 later records. All rates in \%.}
\label{tab:posthoc}
\begin{tabular*}{\linewidth}{@{\extracolsep{\fill}}lccccccccccc@{}}
\toprule
&\multicolumn{4}{c}{Controls fail}&\multicolumn{3}{c}{Last-frame copy}&\multicolumn{4}{c}{Scaled reference}\\
\cmidrule(lr){2-5}\cmidrule(lr){6-8}\cmidrule(l){9-12}
Predictor & $U$ & $V$ & $U-V$ & 95\% CI & Shorter & Yes & No & $\beta$ & Success & Change & 95\% CI\\
\midrule
V-JEPA L & 20.1 & 0.6 & \ensuremath{+}19.5 & \ensuremath{[16.4,22.6]} & 93.4 & 71.5 & 33.4 & 0.42 & 29.5 & \ensuremath{+}3.6 & \ensuremath{[1.1,6.2]} \\
V-JEPA 2 L & 19.4 & 1.8 & \ensuremath{+}17.6 & \ensuremath{[14.4,20.8]} & 91.5 & 73.4 & 33.5 & 0.35 & 28.7 & \ensuremath{+}3.3 & \ensuremath{[1.0,5.7]} \\
V-JEPA 2 g & 22.1 & 0.9 & \ensuremath{+}21.2 & \ensuremath{[18.3,24.2]} & 89.9 & 63.5 & 43.5 & 0.25 & 28.1 & \ensuremath{-0.1} & \ensuremath{[-2.3,2.0]} \\
V-JEPA 2.1 g & 8.1 & 0.3 & \ensuremath{+}7.8 & \ensuremath{[5.6,10.2]} & 95.2 & 94.9 & 54.4 & 0.70 & 32.1 & \ensuremath{+}23.8 & \ensuremath{[21.4,26.2]} \\
V-JEPA 2.1 G & 5.1 & 0.3 & \ensuremath{+}4.7 & \ensuremath{[2.9,6.8]} & 95.3 & 96.6 & 61.8 & 0.78 & 34.6 & \ensuremath{+}28.2 & \ensuremath{[25.4,31.0]} \\
VideoMAE K400 & 7.1 & 4.1 & \ensuremath{+}3.0 & \ensuremath{[0.9,5.1]} & 84.0 & 61.1 & 41.7 & 0.40 & 8.5 & \ensuremath{+}2.0 & \ensuremath{[0.8,3.2]} \\
VideoMAE SSv2 & 4.1 & 4.1 & \ensuremath{+}0.0 & \ensuremath{[-2.1,2.0]} & 84.0 & 57.5 & 47.0 & 0.34 & 7.7 & \ensuremath{+}2.4 & \ensuremath{[1.4,3.5]} \\
DINO-Foresight & 3.8 & 0.4 & \ensuremath{+}3.3 & \ensuremath{[1.9,5.0]} & 96.1 & 98.8 & 64.6 & 0.80 & 39.2 & \ensuremath{+}34.3 & \ensuremath{[31.9,36.5]} \\
DFoT & 15.5 & 1.0 & \ensuremath{+}14.5 & \ensuremath{[11.8,17.3]} & 88.8 & 95.8 & 55.1 & 0.68 & 34.6 & \ensuremath{+}12.6 & \ensuremath{[10.3,14.9]} \\
Latent-Foresight & 18.3 & 0.6 & \ensuremath{+}17.8 & \ensuremath{[15.3,20.1]} & 96.0 & 95.2 & 45.8 & 0.64 & 43.0 & \ensuremath{+}19.0 & \ensuremath{[16.4,21.7]} \\
\bottomrule
\end{tabular*}
\end{table}

\paragraph{Pairs the Controls Fail.}
RGB and flow both fail 1,067 pairs from 817 records. If a predictor had no information about the history on these pairs, swapping the two histories would not matter, and $U$ and $V$ would be equally likely whatever its preference between candidates. Table~\ref{tab:posthoc} tests the difference. All predictors except VideoMAE SSv2 exceed zero. On location, 153 records defeat both controls, and the intervals of all three predictors include zero.

\paragraph{Combining Controls and Forecasts.}
A regularized logistic model uses the RGB and flow margins, the two rates of the history and the history-free scores of the predictors. We fit it on the main panel and test it on later records from new source groups. The RGB and flow terms alone reach 45.4\% paired success, and adding the history-free scores of all ten predictors gives 48.0\%. Adding their forecasts to this second model gains \ensuremath{+}6.1 points \ensuremath{[3.6,8.6]} and reaches 54.1\%. When each predictor is tested alone against its own history-free scores, only DFoT adds reliably, with \ensuremath{+}2.2 \ensuremath{[0.5,3.9]}.

\paragraph{Persistence.}
A copy of the last observation scores the same two candidates. It prefers the shorter stride on most pairs. Where it prefers the longer stride, predictors choose the shorter one twice less often. The drop is clear for nine of ten predictors, but only V-JEPA L and V-JEPA 2 L then favor the longer stride with intervals below 50\%. Persistence thus explains part of the preference.

\paragraph{Response Threshold.}
The response rate counts any shift $p-q$ above the numerical tolerance. Table~\ref{tab:threshold} raises this threshold to a fraction of the median absolute margin of each model. At a quarter of it, the eight predictors other than VideoMAE still respond on 46.4--76.5\% of cadence pairs, and shifts of this size in the wrong direction occur on at most 6.2\%. For each of the eight the response interval lies above the interval of paired success. The VideoMAE models shift in either direction at similar rates. On PushT objects nine of ten models respond on at least 93.4\% of pairs at the same threshold. A pair with a positive response cannot have both answers reversed, so a failed pair with a response is a repeated choice by construction. The finding is therefore the size of the gap between response and success.

\begin{table}[ht]
\tabstyle\footnotesize
\caption{\textbf{Response above a minimum shift.} Share of pairs (\%) whose margin shifts in the right direction by more than a fraction of the model's median absolute margin. Zero is the response rate used elsewhere. Wrong way is the share shifting against the evidence by more than 0.25. Cadence covers all 1,300 recordings with equal domain weights, and PushT the main starts.}
\label{tab:threshold}
\begin{tabular*}{\linewidth}{@{\extracolsep{\fill}}lcccccccc@{}}
\toprule
& \multicolumn{6}{c}{Minimum shift} & Wrong way & Both\\
\cmidrule(lr){2-7}
Model & 0 & 0.05 & 0.1 & 0.25 & 0.5 & 1 & 0.25 & correct \up\\
\midrule
\multicolumn{9}{@{}l}{\textit{Cadence}}\\
V-JEPA L & 92.2 & 89.0 & 86.2 & 76.5 & 63.0 & 43.2 & 2.5 & 25.1 \\
V-JEPA 2 L & 89.5 & 86.4 & 83.6 & 74.2 & 60.4 & 39.9 & 3.5 & 24.8 \\
V-JEPA 2 g & 89.1 & 86.7 & 84.0 & 76.0 & 63.8 & 44.5 & 4.0 & 27.7 \\
V-JEPA 2.1 g & 92.4 & 87.8 & 84.5 & 73.3 & 60.6 & 41.9 & 1.7 & 8.2 \\
V-JEPA 2.1 G & 92.4 & 85.8 & 80.1 & 68.1 & 53.1 & 29.3 & 1.9 & 5.9 \\
VideoMAE K400 & 58.8 & 42.1 & 37.2 & 28.4 & 20.3 & 13.6 & 16.1 & 6.5 \\
VideoMAE SSv2 & 56.8 & 38.4 & 33.7 & 25.9 & 18.2 & 11.5 & 17.1 & 4.9 \\
DINO-Foresight & 88.8 & 72.5 & 61.6 & 46.4 & 35.1 & 24.1 & 2.3 & 5.0 \\
DFoT & 79.7 & 72.2 & 69.1 & 62.3 & 55.7 & 48.1 & 6.2 & 21.3 \\
Latent-Foresight & 87.0 & 73.9 & 68.0 & 57.1 & 46.8 & 37.6 & 4.4 & 22.9 \\
\midrule
\multicolumn{9}{@{}l}{\textit{PushT object goals}}\\
JEPA-WM & 100.0 & 100.0 & 100.0 & 100.0 & 100.0 & 98.4 & 0.0 & 99.2 \\
DINO-WM & 100.0 & 100.0 & 100.0 & 100.0 & 100.0 & 98.4 & 0.0 & 98.8 \\
LeWM & 100.0 & 100.0 & 100.0 & 100.0 & 100.0 & 85.9 & 0.0 & 86.7 \\
H-JEPA (L1) & 99.2 & 99.2 & 99.2 & 99.2 & 95.7 & 83.6 & 0.8 & 79.7 \\
FlexiWorld & 100.0 & 100.0 & 100.0 & 100.0 & 96.5 & 77.3 & 0.0 & 60.5 \\
L$^2$WM & 97.3 & 97.3 & 97.3 & 94.5 & 89.8 & 73.4 & 2.0 & 56.3 \\
EpiWM & 100.0 & 100.0 & 100.0 & 100.0 & 98.0 & 81.6 & 0.0 & 46.1 \\
INTACT E1 & 98.4 & 98.4 & 98.0 & 96.5 & 88.3 & 64.1 & 1.2 & 44.5 \\
LeWAM & 98.8 & 98.4 & 97.7 & 93.4 & 85.2 & 64.1 & 0.0 & 36.7 \\
SALT & 71.5 & 66.8 & 64.1 & 55.5 & 41.4 & 24.6 & 19.1 & 14.5 \\
\bottomrule
\end{tabular*}
\end{table}

\paragraph{Scaled Reference.}
After seeing the persistence result we scaled the last-frame reference by a factor $\beta$. It is the least-squares slope of the mean margin on the reference margin over the 86 development recordings. Nine of ten predictors improve on the 1,063 later records, and none exceeds the RGB control. This test is exploratory, and Table~\ref{tab:correction} remains the frozen result.

\paragraph{Correction and the Reversal.}
Table~\ref{tab:fair} compares V-JEPA 2.1 g with 2 g on cadence under three scores of the same forecasts. The frozen correction subtracts the last-frame reference for 2.1 g and the uniform-image reference for 2 g, as chosen on the development recordings. V-JEPA 2.1 g trails less under it and leads on the later records under the scaled reference. On those records the frozen correction raises 2.1 g from 8.4\% to 17.2\% and lowers 2 g from 28.3\% to 23.1\%, so part of the smaller gap is a loss. On the main panel the scaled difference is not resolved. The response rate, which no shared offset can change, is \ensuremath{+}2.2 \ensuremath{[-0.7,5.2]} and \ensuremath{+}3.4 \ensuremath{[1.7,5.2]} points higher for 2.1 g on the two sets. Across all ten predictors, 16, 10 and 6 of 45 pairs swap between cadence and location on both panels under the three scores, and 7, 13 and 20 keep their order. All 6 swaps that remain under the scaled reference are between an older V-JEPA model and a VideoMAE model.

\begin{table}[ht]
\tabstyle\small
\caption{\textbf{Cadence of two V-JEPA models under corrected scores.} Domain-balanced paired success (\%, $\uparrow$), and the paired difference of 2.1 g minus 2 g in points with its 95\% interval. Raw and Frozen follow Table~\ref{tab:correction}. Scaled is post hoc.}
\label{tab:fair}
\begin{tabular*}{\linewidth}{@{\extracolsep{\fill}}lcccccccc@{}}
\toprule
&\multicolumn{4}{c}{Main panel (237 records)}&\multicolumn{4}{c}{Later records (1,063)}\\
\cmidrule(lr){2-5}\cmidrule(l){6-9}
Score & 2 g & 2.1 g & Difference & 95\% CI & 2 g & 2.1 g & Difference & 95\% CI\\
\midrule
Raw & 27.8 & 8.7 & \ensuremath{-19.1} & \ensuremath{[-23.4,-14.5]} & 28.3 & 8.4 & \ensuremath{-19.9} & \ensuremath{[-22.4,-17.3]} \\
Frozen & 22.9 & 13.4 & \ensuremath{-9.5} & \ensuremath{[-13.2,-5.7]} & 23.1 & 17.2 & \ensuremath{-5.9} & \ensuremath{[-8.2,-3.7]} \\
Scaled & 28.1 & 31.6 & \ensuremath{+}3.4 & \ensuremath{[-4.0,10.4]} & 28.1 & 32.1 & \ensuremath{+}4.0 & \ensuremath{[1.4,6.5]} \\
\bottomrule
\end{tabular*}
\end{table}

\paragraph{Hard Records and the Reversal.}
On the 85 records where RGB fails location and both cadence pairs, V-JEPA 2.1 g minus 2 g is \ensuremath{+}10.1 points \ensuremath{[0.3,21.5]} on location and \ensuremath{+}12.6 \ensuremath{[3.4,23.7]} on cadence. The cadence sign comes from three domains with one to three records each. The reversal is therefore not established on this subset.

\paragraph{Ranking Swaps in PushT.}
For all 45 pairs of the ten action models we compare paired success on object goals and on pusher goals. A pair swaps when both 95\% intervals exclude zero with opposite signs, and 10 pairs swap on both sets of starts. LeWM minus LeWAM is \ensuremath{+}50.0 points \ensuremath{[42.2,57.8]} on object goals and \ensuremath{-18.8} \ensuremath{[-24.6,-12.9]} on pusher goals, and \ensuremath{+}42.2 \ensuremath{[34.8,49.2]} and \ensuremath{-20.3} \ensuremath{[-26.2,-14.8]} on the second set. With encoded real endpoints the main-set differences are \ensuremath{+}4.3 and \ensuremath{-10.2}. The object gap thus arises mostly in the forecast, while about half of the pusher gap is already present in the representation.

\begin{table}[ht]
\tabstyle\footnotesize\setlength{\tabcolsep}{3pt}
\caption{\textbf{Object decisions in PushT.} Share of pairs (\%) with both goals right ($U$), both wrong ($V$) or the same plan chosen twice ($F$), and the share that respond in the right direction ($R$). Ref.\ is the change in $U$, in points, after subtracting the distance to the start image. Main starts use side contacts, and the second set keeps the contact layout of the development starts. Each has 128 starts and 256 pairs.}
\label{tab:object}
\begin{tabular*}{\linewidth}{@{\extracolsep{\fill}}lcccccccccc@{}}
\toprule
&\multicolumn{5}{c}{Main starts}&\multicolumn{5}{c}{Second set}\\
\cmidrule(lr){2-6}\cmidrule(l){7-11}
Model & $U$ & $V$ & $F$ & $R$ & Ref. & $U$ & $V$ & $F$ & $R$ & Ref.\\
\midrule
JEPA-WM & 99.2 & 0.0 & 0.8 & 100.0 & \ensuremath{-6.3} & 100.0 & 0.0 & 0.0 & 100.0 & \ensuremath{-0.4} \\
DINO-WM & 98.8 & 0.0 & 1.2 & 100.0 & \ensuremath{-3.9} & 100.0 & 0.0 & 0.0 & 100.0 & 0.0 \\
LeWM & 86.7 & 0.0 & 13.3 & 100.0 & \ensuremath{-53.9} & 72.7 & 0.0 & 27.3 & 98.4 & \ensuremath{-21.5} \\
H-JEPA (L1) & 79.7 & 0.0 & 20.3 & 99.2 & \ensuremath{-73.0} & 41.4 & 0.4 & 58.2 & 97.3 & \ensuremath{-12.9} \\
FlexiWorld & 60.5 & 0.0 & 39.5 & 100.0 & \ensuremath{-52.7} & 35.5 & 0.0 & 64.5 & 100.0 & \ensuremath{-2.7} \\
L$^2$WM & 56.3 & 0.0 & 43.8 & 97.3 & \ensuremath{-53.5} & 34.4 & 1.6 & 64.1 & 85.9 & \ensuremath{-10.2} \\
EpiWM & 46.1 & 0.0 & 53.9 & 100.0 & \ensuremath{-44.5} & 57.8 & 0.0 & 42.2 & 98.8 & \ensuremath{-16.0} \\
INTACT E1 & 44.5 & 0.8 & 54.7 & 98.4 & \ensuremath{-29.7} & 32.8 & 0.0 & 67.2 & 100.0 & \ensuremath{-0.8} \\
LeWAM & 36.7 & 0.0 & 63.3 & 98.8 & \ensuremath{-24.6} & 30.5 & 1.2 & 68.4 & 91.4 & \ensuremath{+}2.7 \\
SALT & 14.5 & 5.5 & 80.1 & 71.5 & \ensuremath{-3.1} & 6.3 & 9.4 & 84.4 & 37.9 & \ensuremath{+}0.4 \\
\bottomrule
\end{tabular*}
\end{table}

\paragraph{Object Decisions in PushT.}
Table~\ref{tab:object} splits the object decisions of Table~\ref{tab:action} and repeats them on a second set of starts. Success falls for seven models there, most for H-JEPA (79.7\% to 41.4\%). SALT also responds on only 37.9\% of pairs, so on this set its forecasts lack the evidence itself. The only stored reference that ignores the goal is the distance from the forecast to the start image. Subtracting it lowers object success for every model on the main starts. In TwoRoom, responses to the goal stay between 41.8\% and 52.1\% with the layout fixed, near the 50\% expected without information, and 5.1--41.4\% of pairs are reversed.

\subsection{Choice Among Many Plans}
\label{app:pool}
This experiment asks whether the object test in PushT says anything about a larger decision. The pool, the metrics and the analysis were fixed before any model scored it.

\paragraph{Pool.}
Each of 128 new starts has 16 contacts that vary in location and depth, and each contact ends at four parking places. All 64 plans are executed in the simulator. A start has four goals, one per parking place, each from a separate plan with a new contact. For a goal we remove the 16 plans that park where the goal does, which leaves 48 candidates. Contact and parking are fully crossed, so a chooser that follows the pusher performs at chance. We dropped two starts in which the pusher touched the boundary.

\paragraph{Metrics.}
A model picks the plan whose forecast is closest to the goal image. Regret is the object error of that plan minus the smallest error in the pool, divided by the same quantity for a random choice. Top-1 and Top-5 give the share of goals for which the chosen contact is the best or among the best five of 16. Chance is 6.25\% and 31.25\%.

\begin{table}[ht]
\tabstyle\small
\caption{\textbf{Choosing among 48 plans in PushT.} Regret is relative to a random choice (0 best, 1 random, $\downarrow$), with 95\% intervals. Real is the regret with encoded real endpoints. Paired object repeats Table~\ref{tab:action} (\%). Forecast error is the median distance to the encoded real endpoint relative to a copy of the start image.}
\label{tab:pool}
\begin{tabular*}{\linewidth}{@{\extracolsep{\fill}}lccccccc@{}}
\toprule
Model & Regret & 95\% CI & Top-1 & Top-5 & Real & Paired object & Forecast error\\
\midrule
DINO-WM & 0.13 & \ensuremath{[0.11,0.15]} & 51.0 & 94.1 & 0.03 & 98.8 & 0.15 \\
JEPA-WM & 0.16 & \ensuremath{[0.13,0.19]} & 47.5 & 94.3 & 0.04 & 99.2 & 0.17 \\
LeWM & 0.39 & \ensuremath{[0.34,0.43]} & 21.7 & 76.6 & 0.03 & 86.7 & 0.21 \\
H-JEPA (L1) & 0.53 & \ensuremath{[0.47,0.58]} & 18.8 & 61.1 & 0.08 & 79.7 & 0.20 \\
FlexiWorld & 0.55 & \ensuremath{[0.50,0.60]} & 18.2 & 59.4 & 0.18 & 60.5 & 0.17 \\
L$^2$WM & 0.70 & \ensuremath{[0.63,0.77]} & 14.8 & 51.6 & 0.09 & 56.3 & 0.37 \\
INTACT E1 & 0.71 & \ensuremath{[0.64,0.78]} & 16.8 & 50.4 & 0.06 & 44.5 & 0.28 \\
EpiWM & 0.73 & \ensuremath{[0.67,0.80]} & 13.7 & 46.7 & 0.04 & 46.1 & 0.34 \\
LeWAM & 0.80 & \ensuremath{[0.73,0.88]} & 13.9 & 44.7 & 0.13 & 36.7 & 0.25 \\
SALT & 0.88 & \ensuremath{[0.82,0.94]} & 9.2 & 36.1 & 0.20 & 14.5 & 0.62 \\
\bottomrule
\end{tabular*}
\end{table}

\paragraph{Results.}
Across the ten models, regret correlates with paired object success at \ensuremath{-0.98} \ensuremath{[-1.00,-0.90]} and with the forecast error at 0.84 \ensuremath{[0.78,0.92]}. Using paired success on the second set of starts gives \ensuremath{-0.88} \ensuremath{[-0.95,-0.74]}, and the forecast error there gives 0.87 \ensuremath{[0.82,0.95]}, so the advantage over forecast error is not robust. Paired pusher success is unrelated to regret (\ensuremath{-0.10}). Single accuracy on the object test orders the models as well as paired success does (\ensuremath{-0.98}). The evidence thus supports asking about the object, and not a predictive advantage of pairing. With ten models these correlations are descriptive. A high paired score also leaves room for error, since DINO-WM and JEPA-WM pick the best contact for only about half of the goals.

\paragraph{Pusher State.}
DINO-WM and JEPA-WM receive the initial pusher state in addition to the image. Table~\ref{tab:state} replaces it by the training mean or by the state of another start. DINO-WM falls from 98.8\% to 12.5\% on object goals with the mean state, while JEPA-WM keeps 91.8\%. The lead of DINO-WM therefore depends on this input. A wrong state conflicts with the image, so the test shows reliance and not what a model trained without the state would do.

\begin{table}[ht]
\tabstyle\small
\caption{\textbf{Replacing the pusher state.} Paired success (\%, $\uparrow$) on the two sets of starts when the state input is correct, replaced by the training mean, or taken from another start.}
\label{tab:state}
\begin{tabular*}{\linewidth}{@{\extracolsep{\fill}}lcccc@{}}
\toprule
&\multicolumn{2}{c}{Main starts}&\multicolumn{2}{c}{Second set}\\
\cmidrule(lr){2-3}\cmidrule(l){4-5}
Model and state & Object & Pusher & Object & Pusher\\
\midrule
DINO-WM, true state & 98.8 & 100.0 & 100.0 & 100.0 \\
DINO-WM, mean state & 12.5 & 30.1 & 24.6 & 33.2 \\
DINO-WM, other start & 16.0 & 28.9 & 14.8 & 27.7 \\
JEPA-WM, true state & 99.2 & 100.0 & 100.0 & 100.0 \\
JEPA-WM, mean state & 91.8 & 98.4 & 98.8 & 100.0 \\
JEPA-WM, other start & 76.6 & 88.3 & 89.1 & 91.0 \\
\bottomrule
\end{tabular*}
\end{table}

\subsection{Notes on the Cell Results}
\label{app:cells}
Table~\ref{tab:cells} combines panels in proportion to their records, except that location uses the main panel. Event labels in physics are an appearance proxy. Camera view in games asks for the state of a wood block at a fixed crop with the inventory hidden. Goal swap in physics uses encoded endpoints of the two simulated disks. Logged change compares directions of change without a forecast. In physics the corresponding test classifies the ramp setting before release, where V-JEPA 2.1 g reaches 88.6\% and RGB 90.3\%. The setting is already visible at that time, so the cell checks for a shortcut.

When two measurements conflict, the distance must follow one of them. For storms, V-JEPA 2 g, V-JEPA 2.1 g and RGB follow wind speed over distance to land in 57.7\%, 59.5\% and 57.1\% of conflicts. For indoor video they follow translation over rotation in 44.1\%, 46.8\% and 48.4\%.

\subsection{Camera Views}
\label{app:cameras}
On synchronized camera pairs, a frozen V-JEPA 2.1 g encoder matches both states in 96.6\% of KITTI trials and 56.1\% of Physics-IQ trials. In the RoboCasa camera test it matches both in 0.0\% of trials. Every pair there receives a fixed choice, which gives 50\% single accuracy (Eq.~\ref{eq:identity}).

\subsection{Goal Matching on Observed Frames}
\label{app:static}

\paragraph{Swapped Goals.}
For Table~\ref{tab:static} we choose four different frames. We fix two candidates and use two others as goals with opposite correct matches under measured position. We prefer configurations for which at least one match disagrees with the nearest timestamp and then maximize the weaker normalized margin. This is distinct from matching views by depth overlap or forecasting the result of a push. Encoders with matched architecture and training data still rank differently across tasks. On 200 eligible ARKitScenes examples the iBOT minus LeJEPA difference is 10.00 points (\ensuremath{[3.50, 16.50]}). On 192 PushT examples it is \ensuremath{-8.33} (\ensuremath{[-12.30, -4.71]}).

\begin{table}[ht]
\tabstyle
\caption{\textbf{Swapped goals on observed frames.} Paired success (\%, $\uparrow$) and a 95\% interval for the difference from RGB in points. Time selects the closest observation in time, and the construction favors cases on which this shortcut fails. Every encoder scores above RGB on ARKitScenes and below it on PushT.}
\label{tab:static}
\begin{tabular*}{\linewidth}{@{\extracolsep{\fill}}lrrrr@{}}
\toprule
&\multicolumn{2}{c}{ARKitScenes}&\multicolumn{2}{c}{PushT}\\
\cmidrule(lr){2-3}\cmidrule(l){4-5}
Encoder & Both & vs.\ RGB & Both & vs.\ RGB\\
\midrule
I-JEPA H & 62.5 & \ensuremath{[10.0, 27.0]} & 81.8 & \ensuremath{[-15.2, -5.8]} \\
LeVJEPA L & 58.0 & \ensuremath{[6.0, 22.0]} & 84.9 & \ensuremath{[-12.2, -2.6]} \\
DINOv2 L & 62.0 & \ensuremath{[10.0, 26.5]} & 79.2 & \ensuremath{[-18.3, -7.8]} \\
DINO B & 54.5 & \ensuremath{[2.5, 18.5]} & 84.9 & \ensuremath{[-12.1, -2.6]} \\
iBOT B & 65.5 & \ensuremath{[13.0, 30.0]} & 81.3 & \ensuremath{[-16.5, -5.3]} \\
LeJEPA B & 55.5 & \ensuremath{[3.5, 19.5]} & 89.6 & \ensuremath{[-7.1, 1.6]} \\
V-JEPA L & 59.5 & \ensuremath{[7.0, 24.0]} & 85.4 & \ensuremath{[-11.5, -2.1]} \\
V-JEPA 2 L & 57.5 & \ensuremath{[4.0, 23.0]} & 84.4 & \ensuremath{[-13.0, -2.7]} \\
V-JEPA 2 g & 59.0 & \ensuremath{[6.0, 24.0]} & 80.7 & \ensuremath{[-17.1, -6.2]} \\
V-JEPA 2.1 B & 52.0 & \ensuremath{[0.0, 16.5]} & 91.7 & \ensuremath{[-3.2, 2.1]} \\
V-JEPA 2.1 L & 56.0 & \ensuremath{[3.5, 20.5]} & 89.1 & \ensuremath{[-6.7, 0.5]} \\
V-JEPA 2.1 g & 62.0 & \ensuremath{[9.0, 27.0]} & 88.0 & \ensuremath{[-8.2, 0.0]} \\
V-JEPA 2.1 G & 66.0 & \ensuremath{[13.5, 30.5]} & 89.1 & \ensuremath{[-6.8, 0.5]} \\
Time & 5.5 & \na & 27.1 & \na \\
RGB & 44.0 & \na & 92.2 & \na \\
\bottomrule
\end{tabular*}
\end{table}

\paragraph{Geometric Overlap.}
Camera pose and depth give the fraction of scene content shared with each candidate view. We require at least 0.3 overlap for the better view, a difference of at least 0.2, and at least 30 eligible comparisons per recording. TUM contributes 25 of 26 recordings across 4 settings. ARKitScenes contributes 830,790 comparisons, averaged first by visit. On the subset where pixel distance chooses incorrectly, the LeVJEPA minus I-JEPA difference has interval \ensuremath{[-11.69, -9.53]} points. Across the eligible TUM recordings LeVJEPA exceeds I-JEPA by 4.12 points overall and trails it by 6.81 points where pixel distance is wrong. On 200 ARKitScenes visits the overall difference is \ensuremath{-0.99} points (\ensuremath{[-1.70, -0.29]}), so the advantage does not transfer, while the deficit on pixel errors persists at \ensuremath{-10.60} points. Conditioning on a baseline error defines a diagnostic slice and changes the population.

\subsection{Actions, Goals and Risk}
\label{app:action}

\begin{table}[t]
\tabstyle
\caption{\textbf{Crossed goals in PushT.} Both goals must be matched correctly (\%, higher is better). Enc.\ uses encoded simulator endpoints and Pred.\ uses predicted endpoints. The first four columns use the same side contacts. The last two use a separate spacing sweep and report predicted object matching at two commanded offsets.}
\label{tab:push}
\begin{tabular*}{\linewidth}{@{\extracolsep{\fill}}lrrrrrr@{}}
\toprule
&\multicolumn{2}{c}{Object}&\multicolumn{2}{c}{Pusher}&\multicolumn{2}{c}{Offset}\\
\cmidrule(lr){2-3}\cmidrule(lr){4-5}\cmidrule(l){6-7}
System & Enc. & Pred. & Enc. & Pred. & 2 & 32 \\
\midrule
DINO-WM~\citep{dinowm} & 100.0 & 98.8 & 100.0 & 100.0 & 32.8 & 100.0 \\
JEPA-WM~\citep{jwm} & 100.0 & 99.2 & 100.0 & 100.0 & 23.8 & 100.0 \\
LeWM~\citep{lewm} & 100.0 & 86.7 & 89.1 & 78.1 & 16.4 & 84.4 \\
EpiWM & 99.6 & 46.1 & 94.1 & 88.3 & 5.9 & 56.6 \\
INTACT E1~\citep{intact} & 99.2 & 44.5 & 95.7 & 90.6 & 3.5 & 43.4 \\
LeWAM~\citep{lewam} & 95.7 & 36.7 & 99.2 & 96.9 & 7.8 & 41.8 \\
SALT~\citep{salt} & 95.7 & 14.5 & 96.1 & 96.5 & 1.2 & 14.8 \\
H-JEPA (L1)~\citep{hjepa} & 100.0 & 79.7 & 91.4 & 83.2 & 9.8 & 69.5 \\
FlexiWorld~\citep{flexi} & 99.2 & 60.5 & 99.6 & 92.6 & 7.0 & 56.3 \\
L$^2$WM~\citep{l2wm} & 100.0 & 56.3 & 91.8 & 89.8 & 7.0 & 54.7 \\
\bottomrule
\end{tabular*}
\end{table}

\paragraph{Contact Resolution.}
We compute each $2\times 2$ cost matrix separately for the two reciprocal goal assignments. A margin must exceed $10^{-7}\max(\max C_{\rm real},10^{-12})$, where $C_{\rm real}$ compares encoded real endpoints. We keep this tolerance when substituting predictions. The offset sweep in Table~\ref{tab:push} varies the separation of the commanded contacts. At offset 2, DINO-WM and JEPA-WM identify both object goals in 32.8\% and 23.8\% of comparisons. At offset 32 these scores reach 100.0\% and 100.0\%. Endpoint matching conditions on the two executed plans. It leaves search over new actions untested.

\paragraph{Moved Doorways.}
For each of 256 starts in TwoRoom, two 25-step plans follow different routes to the same unobstructed endpoint. One route clears a wall. The other is blocked. Moving the doorway reverses which plan crosses. Each layout has independent goal images for crossing and staying on the starting side. We compare the two forecast endpoints to each goal image. Of the starts, 128 pair a layout that has the training doorway with a shifted one, and 128 use two shifted doorways. Pair in Table~\ref{tab:rooms} averages over both groups. With two shifted doorways it is 5.5--33.6\%, while 4.7--32.8\% of pairs are reversed and 29.7--54.3\% respond in the right direction.

\begin{table}[ht]
\tabstyle
\caption{\textbf{TwoRoom decisions (\%, $\uparrow$).} Single counts individual choices. Pair requires both goals in a layout, and Four requires both goals in both layouts. The remaining columns repeat Four with a real observation at step 15 held fixed, a forecast restarted there, or the two true endpoints. All distances succeed on true endpoints, while open-loop forecasts almost never pass all four.}
\label{tab:rooms}
\begin{tabular*}{\linewidth}{@{\extracolsep{\fill}}lrrrrrr@{}}
\toprule
Model & Single & Pair & Four & Hold 15 & Restart & Real\\
\midrule
LeWM & 49.1 & 36.7 & 0.0 & 6.3 & 74.6 & 100.0 \\
EpiWM & 61.3 & 27.7 & 0.0 & 39.8 & 52.0 & 100.0 \\
INTACT E1 & 53.8 & 31.4 & 1.2 & 32.0 & 43.8 & 100.0 \\
LeWAM & 52.6 & 41.8 & 0.0 & 30.5 & 99.2 & 100.0 \\
SALT & 48.2 & 32.2 & 0.4 & 10.9 & 77.7 & 100.0 \\
FlexiWorld & 51.1 & 37.3 & 0.4 & 29.3 & 58.6 & 100.0 \\
L$^2$WM & 48.7 & 38.9 & 0.0 & 41.8 & 67.2 & 100.0 \\
\bottomrule
\end{tabular*}
\end{table}

Every distance identifies both goals in both layouts when given the actual endpoints (Table~\ref{tab:rooms}). Restarting with a real observation at step 15 also improves every model. By that time the two paths may already be visibly separated. Comparing a restart with simply retaining that observation measures the extra benefit of predicting the suffix.

\paragraph{Kitchen Heights.}
For simulated RoboCasa kitchens, RoboJEPA predicts the outcomes of 12 gripper-closing times, and we compare branches by the final height of the object. Over 5,007 comparisons in 12 kitchens, open-loop predictions order 48.7\% correctly and encoded real endpoints 79.3\%. Closing time is a strong shortcut in this task. On the 201 comparisons where it disagrees with height, real endpoints order only 36.1\% correctly. The task therefore does not isolate object height, and we leave it out of the main comparison.

\paragraph{Risk Estimates.}
Table~\ref{tab:risk} applies the readout of Section~\ref{app:risk} to eight PushT models. We did not run DINO-WM and JEPA-WM on this test. We added the five command summaries after seeing the scores of two models. Three integrate the commands with the known pusher controller, without contact, and compare the last five positions, the final position or the whole path. The other two compare the net command and the cumulative commands. The main text reports the first because it has the lowest error of the five at 30 commands, so this choice was also made after the fact. With 15 commands the net command reaches 0.0527, below the best model at 0.0532.

\begin{table}[ht]
\tabstyle
\caption{\textbf{Risk estimates from partial commands.} Brier score ($\downarrow$) by number of observed commands for the same event at step 30, with 51 queries for each of 132 initial states. With 30 commands, learned forecasts and the five command summaries all improve on raw commands.}
\label{tab:risk}
\begin{tabular*}{0.87\linewidth}{@{\extracolsep{\fill}}lrrr@{}}
\toprule
Distance or control & 5 & 15 & 30\\
\midrule
Support frequency & 0.0660 & 0.0660 & 0.0660 \\
Command distance & 0.0639 & 0.0658 & 0.0677 \\
Pusher, last five positions & 0.0616 & 0.0552 & 0.0465 \\
Pusher, final position & 0.0604 & 0.0528 & 0.0467 \\
Pusher, whole path & 0.0616 & 0.0573 & 0.0495 \\
Net command & 0.0603 & 0.0527 & 0.0471 \\
Cumulative command path & 0.0619 & 0.0575 & 0.0497 \\
LeWM & 0.0609 & 0.0544 & 0.0466 \\
EpiWM & 0.0613 & 0.0555 & 0.0460 \\
INTACT E1 & 0.0606 & 0.0538 & 0.0449 \\
LeWAM & 0.0603 & 0.0532 & 0.0462 \\
SALT & 0.0608 & 0.0550 & 0.0501 \\
H-JEPA (L1) & 0.0611 & 0.0540 & 0.0463 \\
FlexiWorld & 0.0605 & 0.0536 & 0.0447 \\
L$^2$WM & 0.0606 & 0.0537 & 0.0453 \\
\bottomrule
\end{tabular*}
\end{table}

\section{Release and Reproducibility}
\label{app:release}

\paragraph{Public Release.}
We release \href{https://github.com/openhe-hub/jepa-le}{code} for scoring all six kinds of readout and for running the models on the tests, together with a small worked example. The \href{https://huggingface.co/datasets/openhe/jepa-le}{dataset} contains 3,718 of the 6,079 inputs of the main experiments, all 128 inputs of the PushT plan choice and scores for individual examples. Table~\ref{tab:licenses} shows which sources we can redistribute. A \href{https://openhe-hub.github.io/jepa-le/}{project page} shows 15 evaluation inputs and 107 pilot examples. The pilot examples do not count toward the evaluation.

\paragraph{Scope of Reproduction.}
The dataset lists the source and frame positions of all 1,300 temporal records. It also gives the $2\times2$ scores of ten predictors on all 2,600 windows, which reproduce every count in Table~\ref{tab:bybatch} and the domain-balanced cadence rates. Images for 399 temporal records are included. The remaining recordings must come from their providers.

Scores for individual examples also cover location, reuse, goals, actions, camera view and object state. They leave out Minecraft VPT and BASALT, Physics 101, the PushT expert recordings and the Franka development recordings, because we found no clear license for these sources. The released scores reproduce at least 577 of the 1,623 measured values in this paper with their intervals, including every result on PushT branches, TwoRoom, Rails and RoboCasa kitchens. The location and reuse averages, the score corrections and the risk test need the omitted scores.

The released code runs the models on cadence and location for all ten predictors, reuse, image distances, PushT branches, the PushT plan choice, TwoRoom and kitchens. It also covers the replaced pusher states, the 256-pixel control and the reference frames from other recordings. For the risk test we release the code without the recordings. Optical flow, image registration and the preparation of inputs are not included and follow Section~\ref{app:protocols}. On a few examples per test the released code repeats every decision that enters our results, and its scores differ by less than 0.1\% except for DFoT. The sampled forecasts of DFoT depend on the type of GPU, which changes its location maps by up to 1\%.

\paragraph{Compute.}
All experiments run inference on released checkpoints. The main experiments used 45.0 GPU-hours, of which 32.2 were on NVIDIA A100 cards with 40 or 80 GB, 6.6 on H100 NVL and 6.2 on H200. Each run used one GPU and at most 60 GB of host memory, and the longest took 2.4 hours. CPU-only computation took another 19.4 hours on 16 cores. The location runs for seven more predictors, the 256-pixel control and the PushT plan choice added 10.1 GPU-hours on A100 cards, including tests. Incomplete or repeated runs of the main experiments used at least another 4.3 GPU-hours. These totals exclude the pilot study, data preparation and statistical analysis.

\paragraph{Use of AI Tools.}
We used AI assistants, including Claude and Codex, to draft and edit text, to help write the experiment, analysis and plotting code, and to help carry out the post hoc analyses in Section~\ref{app:posthoc}. The authors take full responsibility for the content.
\clearpage
\section*{ICWM Paper Checklist}
\begin{enumerate}

\item {\bf Claims}
    \item[] Question: Do the main claims made in the abstract and introduction accurately reflect the paper's contributions and scope?
    \item[] Answer: \answerYes{}
    \item[] Justification: Sections~\ref{sec:design} and \ref{sec:results} specify the decisions and the populations to which the findings apply.

\item {\bf Limitations}
    \item[] Question: Does the paper discuss the limitations of the work performed by the authors?
    \item[] Answer: \answerYes{}
    \item[] Justification: Section~\ref{sec:limits} addresses pretraining overlap, alternative readouts and deployment limits.

\item {\bf Theory assumptions and proofs}
    \item[] Question: For each theoretical result, does the paper provide the full set of assumptions and a complete (and correct) proof?
    \item[] Answer: \answerYes{}
    \item[] Justification: Section~\ref{sec:pairs} states the tie conditions. Appendix~\ref{app:pairs} derives the accuracy identity and offset criterion.

    \item {\bf Experimental result reproducibility}
    \item[] Question: Does the paper fully disclose all the information needed to reproduce the main experimental results of the paper to the extent that it affects the main claims and/or conclusions of the paper (regardless of whether the code and data are provided or not)?
    \item[] Answer: \answerYes{}
    \item[] Justification: Section~\ref{sec:protocol} and Appendix~\ref{app:protocols} define every comparison, and Table~\ref{tab:hyper} lists the settings. Table~\ref{tab:weights} gives the public source of all evaluated weights. The public dataset gives the source and frame positions of all temporal records.
    \item[] Guidelines:
    \begin{itemize}
        \item The answer NA means that the paper does not include experiments.
        \item If the paper includes experiments, a No answer to this question will not be perceived well by the reviewers: Making the paper reproducible is important, regardless of whether the code and data are provided or not.
        \item If the contribution is a dataset and/or model, the authors should describe the steps taken to make their results reproducible or verifiable. 
        \item Depending on the contribution, reproducibility can be accomplished in various ways. For example, if the contribution is a novel architecture, describing the architecture fully might suffice, or if the contribution is a specific model and empirical evaluation, it may be necessary to either make it possible for others to replicate the model with the same dataset, or provide access to the model. In general. releasing code and data is often one good way to accomplish this, but reproducibility can also be provided via detailed instructions for how to replicate the results, access to a hosted model (e.g., in the case of a large language model), releasing of a model checkpoint, or other means that are appropriate to the research performed.
        \item While ICWM does not require releasing code, the conference does require all submissions to provide some reasonable avenue for reproducibility, which may depend on the nature of the contribution. For example
        \begin{enumerate}
            \item If the contribution is primarily a new algorithm, the paper should make it clear how to reproduce that algorithm.
            \item If the contribution is primarily a new model architecture, the paper should describe the architecture clearly and fully.
            \item If the contribution is a new model (e.g., a large language model), then there should either be a way to access this model for reproducing the results or a way to reproduce the model (e.g., with an open-source dataset or instructions for how to construct the dataset).
            \item We recognize that reproducibility may be tricky in some cases, in which case authors are welcome to describe the particular way they provide for reproducibility. In the case of closed-source models, it may be that access to the model is limited in some way (e.g., to registered users), but it should be possible for other researchers to have some path to reproducing or verifying the results.
        \end{enumerate}
    \end{itemize}

\item {\bf Open access to data and code}
    \item[] Question: Does the paper provide open access to the data and code, with sufficient instructions to faithfully reproduce the main experimental results, as described in supplemental material?
    \item[] Answer: \answerNo{}
    \item[] Justification: Access is partial. Public code and scores reproduce the cadence results. The dataset contains 3,718 of 6,079 model inputs and leaves out sources whose terms restrict redistribution. Scores for the other tests omit four sources without a clear license, so they reproduce at least 577 of 1,623 measured values. The released code runs the models on the tests listed in the appendix, but does not prepare the inputs (Appendix~\ref{app:release}).
    \item[] Guidelines:
    \begin{itemize}
        \item The answer NA means that paper does not include experiments requiring code.
        \item Please see the ICWM code and data submission guidelines (as published by the ICWM organizers) for more details.
        \item While we encourage the release of code and data, we understand that this might not be possible, so “No” is an acceptable answer. Papers cannot be rejected simply for not including code, unless this is central to the contribution (e.g., for a new open-source benchmark).
        \item The instructions should contain the exact command and environment needed to run to reproduce the results. See the ICWM code and data submission guidelines for more details.
        \item The authors should provide instructions on data access and preparation, including how to access the raw data, preprocessed data, intermediate data, and generated data, etc.
        \item The authors should provide scripts to reproduce all experimental results for the new proposed method and baselines. If only a subset of experiments are reproducible, they should state which ones are omitted from the script and why.
        \item Providing as much information as possible in supplemental material (appended to the paper) is recommended, but including URLs to data and code is permitted.
    \end{itemize}

\item {\bf Experimental setting/details}
    \item[] Question: Does the paper specify all the training and test details (e.g., data splits, hyperparameters, how they were chosen, type of optimizer, etc.) necessary to understand the results?
    \item[] Answer: \answerYes{}
    \item[] Justification: We train no models. Section~\ref{sec:protocol} and Appendices~\ref{app:data}, \ref{app:models} and~\ref{app:protocols} specify data selection, input budgets, action horizons and scoring rules. Table~\ref{tab:hyper} collects the settings.

\item {\bf Experiment statistical significance}
    \item[] Question: Does the paper report error bars suitably and correctly defined or other appropriate information about the statistical significance of the experiments?
    \item[] Answer: \answerYes{}
    \item[] Justification: Section~\ref{sec:protocol} specifies the paired sampling units, confidence level and limitations. Tables~\ref{tab:rate} and~\ref{tab:push} give descriptive results.

\item {\bf Experiments compute resources}
    \item[] Question: For each experiment, does the paper provide sufficient information on the computer resources (type of compute workers, memory, time of execution) needed to reproduce the experiments?
    \item[] Answer: \answerYes{}
    \item[] Justification: Appendix~\ref{app:release} reports accelerator types, GPU-hours, CPU time, host memory and the cost of incomplete runs. It states that the pilot study, data preparation and statistical analysis are not included.
    
\item {\bf Code of ethics}
    \item[] Question: Does the research conducted in the paper conform, in every respect, with the ICWM Code of Ethics (as published by the ICWM organizers)?
    \item[] Answer: \answerYes{}
    \item[] Justification: The work evaluates released models on existing datasets and simulators. It involves no new human participants and no new personal data, and it follows upstream licenses.
    \item[] Guidelines:
    \begin{itemize}
        \item The answer NA means that the authors have not reviewed the ICWM Code of Ethics.
        \item If the authors answer No, they should explain the special circumstances that require a deviation from the Code of Ethics.
    \end{itemize}

\item {\bf Broader impacts}
    \item[] Question: Does the paper discuss both potential positive societal impacts and negative societal impacts of the work performed?
    \item[] Answer: \answerYes{}
    \item[] Justification: Section~\ref{sec:limits} discusses both diagnostic value and possible misuse for safety certification.
    
\item {\bf Safeguards}
    \item[] Question: Does the paper describe safeguards that have been put in place for responsible release of data or models that have a high risk for misuse (e.g., pretrained language models, image generators, or scraped datasets)?
    \item[] Answer: \answerYes{}
    \item[] Justification: Section~\ref{sec:limits} and Appendix~\ref{app:licenses} describe the restrictions on distributing footage. We release no model weights, and the dataset leaves out indoor sequences that feature people.

\item {\bf Licenses for existing assets}
    \item[] Question: Are the creators or original owners of assets (e.g., code, data, models), used in the paper, properly credited and are the license and terms of use explicitly mentioned and properly respected?
    \item[] Answer: \answerYes{}
    \item[] Justification: Tables~\ref{tab:licenses} and~\ref{tab:weights} credit each data source and checkpoint and state its license or terms. They also mark the sources and weights for which we found no explicit license. We do not redistribute those assets.

\item {\bf New assets}
    \item[] Question: Are new assets introduced in the paper well documented and is the documentation provided alongside the assets?
    \item[] Answer: \answerYes{}
    \item[] Justification: The public dataset documents its contents, format, sources and licenses. The code documents how to score a model and includes a worked example. Appendix~\ref{app:release} states what the release omits.
    \item[] Guidelines:
    \begin{itemize}
        \item The answer NA means that the paper does not release new assets.
        \item Researchers should communicate the details of the dataset/code/model as part of their submissions via structured templates. This includes details about training, license, limitations, etc. 
        \item The paper should discuss whether and how consent was obtained from people whose asset is used.
    \end{itemize}

\item {\bf Crowdsourcing and research with human subjects}
    \item[] Question: For crowdsourcing experiments and research with human subjects, does the paper include the full text of instructions given to participants and screenshots, if applicable, as well as details about compensation (if any)? 
    \item[] Answer: \answerNA{}
    \item[] Justification: We used existing collections and simulations without recruiting participants or crowdsourcing annotations.
    \item[] Guidelines:
    \begin{itemize}
        \item The answer NA means that the paper does not involve crowdsourcing nor research with human subjects.
        \item Including this information in the supplemental material is fine, but if the main contribution of the paper involves human subjects, then as much detail as possible should be included in the main paper. 
        \item According to the ICWM Code of Ethics, workers involved in data collection, curation, or other labor should be paid at least the minimum wage in the country of the data collector. 
    \end{itemize}

\item {\bf Institutional review board (IRB) approvals or equivalent for research with human subjects}
    \item[] Question: Does the paper describe potential risks incurred by study participants, whether such risks were disclosed to the subjects, and whether Institutional Review Board (IRB) approvals (or an equivalent approval/review based on the requirements of your country or institution) were obtained?
    \item[] Answer: \answerNA{}
    \item[] Justification: The evaluation did not involve a new participant study.
    \item[] Guidelines:
    \begin{itemize}
        \item The answer NA means that the paper does not involve crowdsourcing nor research with human subjects.
        \item Depending on the country in which research is conducted, IRB approval (or equivalent) may be required for any human subjects research. If you obtained IRB approval, you should clearly state this in the paper. 
        \item We recognize that the procedures for this may vary significantly between institutions and locations, and we expect authors to adhere to the ICWM Code of Ethics and the guidelines for their institution. 
    \end{itemize}

\end{enumerate}
\end{document}